\documentclass[11pt]{article}

\usepackage[preprint]{acl}

\usepackage{times}
\usepackage{latexsym}
\usepackage[T1]{fontenc}
\usepackage[utf8]{inputenc}
\usepackage{microtype}
\usepackage{inconsolata}
\usepackage{graphicx}
\usepackage{booktabs}
\usepackage{amsmath}
\usepackage{amssymb}
\usepackage{tabularx}
\usepackage{enumitem}
\usepackage{xcolor}

\newcommand{\noopsort}[1]{}
\newcommand{\fmini}{\texttt{gpt-4o-mini}}

\title{Marginal-Utility Gating: Context Engineering by\\
Answer-Movement, Not Intrinsic Relevance}

\author{Prashanth Kumar Murali\\
  Independent Researcher\\
  \texttt{prasmurali@microsoft.com}}

\begin{document}
\maketitle

\begin{abstract}
Retrieval-augmented generation helps large language models (LLMs) on some questions and
\emph{hurts} them on others, and it is rarely clear in advance which. We propose deciding
whether to admit a passage by its \emph{marginal utility}: whether it \emph{moves} the
answer (influence) and whether the moved answer should be \emph{trusted} (reliability). We
call this \textbf{Marginal-Utility Gating (MUG)} and test it on two opposite medical QA
benchmarks: MedQA, where retrieval does not help a strong model, and PubMedQA, where gold
context adds $17$--$21$ points. Gates based on the model's verbalized confidence or
self-consistency fall short of the best fixed policy on at least one benchmark. Admitting
context only when it changes the answer, then filtering it and re-answering, is
equivalent to the best fixed policy on both (within $\pm0.05$), while keeping
$1.5$--$8.4\%$ of the final-answer context for a Claude-family answerer (total input
still rises $1.36$--$1.48\times$ with \fmini, Sec.~\ref{sec:cost}).
Influence is cheap to measure, but whether it helps depends on the evidence. When we vary
the poison rate $\rho$ within one dataset, the correlation between movement and benefit
falls and crosses zero at $\rho^\star\!\approx\!0.49$, also under length-matched
distractors. None of the tested estimators based on the model's own signals,
including supervised ones, reliably recovers this sign, so reliability estimation for
adversarial evidence remains open. Code and per-question logs: \url{https://github.com/PKM100/mug}.
\end{abstract}

% ===========================================================================
\section{Introduction}
% ===========================================================================
Retrieval-augmented generation (RAG)~\citep{rag} treats context construction as a
\emph{relevance} problem: retrieve the passages most similar to the query,
concatenate them, and answer. But query relevance does not tell us whether a
passage will improve this model's current answer, which depends on what the model
already knows. A topically
perfect passage can be useless (the model knew the answer) or harmful (a plausible
distractor pulls a correct parametric answer toward a wrong one).

Two medical QA benchmarks show the problem. On \textbf{MedQA}~\citep{medqa}
(USMLE-style multiple choice), a strong model answers $\approx\!96\%$ correctly
closed-book (a smaller model $\approx\!74\%$), and retrieved passages leave the
strong model flat and \emph{lower} the smaller one. On
\textbf{PubMedQA}~\citep{pubmedqa} (yes/no/maybe over abstracts), the same models
score $\approx\!57$--$66\%$ closed-book but $\approx\!78$--$85\%$ with the
\emph{gold} abstract. We call MedQA \emph{context-adverse} and PubMedQA
\emph{evidence-hungry}. The analyses in Secs.~\ref{sec:c1}--\ref{sec:c2} use the
smaller model, which still has headroom on MedQA. Always retrieving is wrong on one
benchmark and never retrieving is wrong on the other, so we ask whether a
\emph{single adaptive policy} can do well on both without knowing which one it is on.

MUG scores a passage by its \emph{effect on the answer} instead of by relevance or
confidence. The simplest version answers closed-book, answers again with the
candidate context, and only if the answer \emph{changed} filters the context and
answers again on what is kept. Triggered by this one-bit test, the policy is
equivalent to the best fixed policy on both benchmarks (within $\pm0.05$). A continuous version,
the shift in the answer distribution, shows that movement predicts how much context
matters but not whether it helps. On PubMedQA, movement mostly means improvement. On
MedQA, it can mean a distractor turned a correct answer into a wrong one. We
therefore treat usefulness as \emph{influence} (does evidence move the answer?) times
\emph{reliability} (should the moved answer be trusted?), and most of the paper is
about how hard the second factor is to estimate.

\paragraph{Contributions.}
\begin{enumerate}[leftmargin=1.2em,itemsep=0pt,topsep=2pt]
\item \textbf{Marginal utility as the admission criterion.} Gates built on verbalized
confidence or self-consistency fall short of the best fixed policy on at least
one benchmark.
\item \textbf{An answer-flip gate} (flip-triggered filtered re-answering) that is
equivalent to the best fixed policy on both benchmarks under a $\pm0.05$ TOST margin,
using $1.5$--$8.4\%$ of naive retrieval's final-answer context (Claude-family) and $2$--$2.6$ LLM calls per question. A lesion study shows the
flip trigger matters on PubMedQA (a matched random trigger loses $14$ points,
$p{\approx}10^{-7}$) and the evaluator filter matters on MedQA.
\item \textbf{Movement and the sign of the effect.} Logit-shift movement correlates
$+0.52$ with context's effect on correctness on PubMedQA and $-0.20$ on MedQA
(pooled $n{=}300$).
\item \textbf{A reliability probe.} An entailment-based groundedness check is
significant on PubMedQA ($p{<}10^{-3}$, $n{=}246$) but uninformative on MedQA
($r{=}{-}0.04$, $p{=}0.60$), so it does not separate helpful from harmful movement
where distractors dominate.
\end{enumerate}

% ===========================================================================
\section{Related Work}
% ===========================================================================
\paragraph{Adaptive and self-reflective retrieval.}
Self-RAG~\citep{selfrag} trains reflection tokens to decide \emph{whether} to
retrieve and to critique passage relevance/support. CRAG~\citep{crag} adds a
retrieval evaluator with corrective actions, FLARE~\citep{flare} retrieves when
next-token confidence drops, and SKR~\citep{skr} gates on whether the model judges
that it already ``knows'' the answer. Self-RAG and CRAG assess evidence, but
their critics score the \emph{relevance or support of a passage} or \emph{generator
confidence}. We score the \emph{counterfactual movement of the answer} that a
passage induces. Adaptive-RAG~\citep{adaptiverag} routes questions via a learned
\emph{question-complexity} classifier, and \citet{whennottotrust} show
retrieval helps mainly on long-tail facts and can hurt on popular ones, a
population-level precursor of our \emph{per-question} regime-dependence. MUG instead estimates separately whether a passage changes the answer and
whether that change can be trusted.

\paragraph{Counterfactual use of context.}
Context-Aware Decoding (CAD)~\citep{cad} contrasts $p(y\mid q,c)$ and
$p(y\mid q)$, the same quantity our logit-shift gate measures. CAD uses the
contrast to \emph{amplify} context in decoding and never decides whether to
\emph{admit or trust} it, so it breaks in the context-adverse regime
(\S\ref{sec:baselines}). ContextCite~\citep{contextcite} attributes answers to
context spans by ablation, a related counterfactual idea used for attribution.

\paragraph{Uncertainty and self-evaluation.}
LLM uncertainty has been estimated via verbalized confidence~\citep{verbalized},
self-consistency~\citep{selfconsistency}, semantic
entropy~\citep{semanticentropy}, and $P(\text{True})$
self-evaluation~\citep{kadavath}. The last is the canonical precedent for our
self-entailment reliability probe and its failure mode. Self-consistency shows
\emph{confident-wrong} saturation (the model agrees with itself $5/5$ times on
wrong answers), so a consistency gate rarely opens. \citet{confcontrol} survey how such signals are used to
control retrieval, inference and deployment; we find that none of them
recovers evidence reliability in our setting.

\paragraph{Compression and knowledge conflict.}
LLMLingua~\citep{llmlingua} and ``lost-in-the-middle'' studies~\citep{lostmiddle}
prune or reorder context \emph{given} its use. They do not ask \emph{whether} it
should override the parametric answer, and compressors can operate downstream of MUG. Work
on parametric/contextual conflict~\citep{knowledgeconflict,longpre}, distraction
by irrelevant context~\citep{distracted}, and Chain-of-Note~\citep{chainofnote}
motivates our sign-of-movement analysis. On MedQA, most of the answer movement
comes from distractors overturning correct answers.

% ===========================================================================
\section{Method: Marginal-Utility Gating}
% ===========================================================================
\paragraph{Setup.}
A question $q$ has answer options and gold label $y^\star$, and $M$ is the LLM. A
closed-book answer is $a_{\mathrm{cb}} = M(q)$ and a context-augmented answer is
$a_{\mathrm{ctx}} = M(q, C)$ for admitted context $C$ drawn from a candidate pool
$\mathcal{P}$. Naive retrieval uses $C=\mathcal{P}$ and closed-book uses $C=\varnothing$.
We report accuracy and, as a cost proxy, the \emph{final-answer retained-context
length} (tokens of $C$ actually sent to produce the returned answer). This is a
\emph{context-window footprint}. It does not measure end-to-end compute, because the
gates issue extra probe/evaluator calls, which we report separately as calls/question
(\S\ref{sec:cost}).

\paragraph{The marginal-utility principle.}
The utility of admitting $C$ is the change it induces in the decision. We define
\emph{influence} as
$m(q, C) = d\big(p(a\mid q),\, p(a\mid q, C)\big)$ and admit $C$ only when
$m\ge\tau_m$. When the model is at its ceiling, $m\approx 0$ and we keep the cheap
closed-book answer. When $C$ bears on $q$, $m$ is large and we pay for context.

\paragraph{Answer-flip gate (discrete influence).}
\label{sec:flipdef}
The one-bit estimator sets $m=\mathbb{1}[a_{\mathrm{cb}}\neq a_{\mathrm{full}}]$
with $a_{\mathrm{full}}=M(q,\mathcal{P})$. Without a flip, we return the
closed-book answer. On a flip, a marginal-utility \emph{evaluator} (one
JSON-returning LLM call, App.~\ref{app:evaluator}) filters the pool to the
passages responsible and the model re-answers on the filtered context. We call
this two-part pipeline \emph{flip-triggered filtered re-answering}. The flip is the
trigger, and the filter is what rescues the adverse regime
(\S\ref{sec:isolation}). It costs
$2$--$2.6$ calls/question and spends \emph{final-answer context} only where context
provably matters. Because the full-pool probe runs on every question, it does not
reduce total input tokens below naive retrieval (\S\ref{sec:cost}).

\paragraph{Logit-shift gate (continuous influence).}
When the answerer exposes token log-probabilities, we form option-letter
distributions $p_{\mathrm{cb}},p_{\mathrm{ctx}}$ and set
$m = \mathrm{TV}(p_{\mathrm{cb}},p_{\mathrm{ctx}})
= \tfrac12\sum_o \lvert p_{\mathrm{cb}}(o)-p_{\mathrm{ctx}}(o)\rvert$, used both as
a gate and as a probe of \emph{how much} context moves the answer. (Claude via the
Copilot API returns no log-probabilities, so logit-shift and grounded gates use
\fmini.)

\paragraph{Grounded gate (influence $\times$ reliability).}
Because influence carries no sign (\S\ref{sec:c1}), we add a \emph{reliability} term
$g(q,C)$, the probability that the admitted context \emph{entails} the moved
answer, from the answer-token log-probability of an entailment probe (``Does the
following evidence support answer $a$? yes/no''). We
admit $C$ iff $m\ge\tau_m \wedge g\ge\tau_g$ and otherwise keep the parametric
answer. The hypothesis is that a distractor yields high influence but low groundedness. We
use $\tau_m{=}0.15$, $\tau_g{=}0.5$, set by inspection on a handful of pilot
questions. They were not tuned on the evaluation sets, and we did not hold out a
formal development split.

% ===========================================================================
\section{Experimental Setup}
% ===========================================================================
\paragraph{Data and regimes.} MedQA~\citep{medqa} (USMLE 4-option MCQ) is the
\emph{context-adverse} regime and PubMedQA~\citep{pubmedqa} (yes/no/maybe) is the
\emph{evidence-hungry} regime. \textbf{The two pools are constructed differently,
and this asymmetry is part of the phenomenon.} MedQA lacks gold evidence, so its
pool is top-$k$ retrieved textbook snippets (MedRAG Textbooks, all potential
distractors). PubMedQA's pool is the \emph{gold} abstract plus $k$ retrieved
textbook distractors (partly \emph{oracle} evidence). The protocol is therefore
not matched, so a matched-pool control (\S\ref{sec:c1}) swaps the gold abstract between
regimes and shows that, within a fixed dataset, evidence quality sets the sign.

\paragraph{Models.} Tables~\ref{tab:ablation} (top) and~\ref{tab:flip} use a
strong Claude-family chat model (via a Copilot-hosted OpenAI-compatible API,
MedQA closed-book $\approx\!96\%$). Because it lacks token log-probabilities, all
log-probability gates and mechanistic analyses use \fmini{} (MedQA closed-book
$\approx\!74\%$). Captions name the answerer. Temperature is $0$ for answering (``subsamples'' vary the question
set and not model stochasticity) and $0.7$ for self-consistency ($N{=}5$).

\paragraph{Protocol and statistics.} Unless noted, $n{=}100$ questions per
dataset per subsample, three random seeds. Seeds draw \emph{largely-disjoint}
question sets ($269$--$282$ distinct questions over three subsamples, $557$--$609$
of $800$ over eight), so we do not claim seed-level replication.
Significance uses a two-sided exact paired McNemar test on questions answered
under \emph{both} conditions, with discordant counts $(b,c)$ and bootstrap $95\%$
CIs. Equivalence claims use TOST against a prespecified margin. We do \emph{not}
correct for multiple comparisons, so secondary $p$-values are descriptive, and
``not significantly different'' alone does \emph{not} demonstrate equivalence.
Overlap, dropout, and None-rate handling are detailed in App.~\ref{app:stats}.

% ===========================================================================
\section{Results}
% ===========================================================================
Intrinsic-signal gates fail the two-regime test and a counterfactual gate passes
it (\S\ref{sec:intrinsic}--\ref{sec:isolation}). The sign of movement depends on
the regime (\S\ref{sec:c1}), and successive reliability estimators fail to
transfer or sit below an oracle ceiling (\S\ref{sec:c2}--\ref{sec:bottleneck}).

\begin{table*}[t]
\centering
\small
\setlength{\tabcolsep}{3pt}
\begin{tabular}{@{}llccrl@{}}
\toprule
Answerer & Gate (signal) & MedQA & PubMedQA & Calls/q & vs.\ best (McNemar) \\
\midrule
Claude-family & Verbalized (intrinsic conf.) & 0.947/0.955/\textbf{0.936} & 0.650/0.840/\textbf{0.740} & 1.1--2.0 & --- \\
($n{=}100$) & Self-consistency (intrinsic) & 0.947/0.955/\textbf{0.947} & 0.660/0.850/\textbf{0.660} & 5.00 & --- \\
 & \textbf{Answer-flip (counterfactual)} & 0.947/0.966/\textbf{0.958} & 0.650/0.850/\textbf{0.850} & 2.0--2.6 & --- \\
\midrule
\fmini{} & Verbalized & 0.743/0.707/\textbf{0.750} & 0.567/0.777/\textbf{0.570} & 1.00 & PubMedQA worse $p{<}10^{-3}$ \\
 & Self-consistency & 0.710/0.670/\textbf{0.710} & 0.570/0.780/\textbf{0.590} & 5.00 & PubMedQA worse $p{=}0.001$ \\
 & \textbf{Answer-flip} & 0.743/0.710/\textbf{0.730} & 0.570/0.780/\textbf{0.793} & 2.0--2.6 & n.s.\ ($0.503,\,0.344$) \\
\bottomrule
\end{tabular}
\caption{Gate ablation across both regimes. Cells are
closed-book\,/\,naive\,/\,\textbf{adaptive} accuracy. \emph{Top:} Claude-family
answerer, one $n{=}100$ subsample. Denominators vary slightly by gate due to
per-condition API failures, so treat closed/naive columns as indicative.
\emph{Bottom:} within-model replication, all on \fmini{} (removing the
cross-answerer confound). Verbalized/flip pool three subsamples ($n{=}300$),
self-consistency one ($n{=}100$). \emph{vs.\ best} is the exact paired McNemar
test against the stronger fixed baseline. Only the counterfactual (flip) gate
reaches the best fixed policy on both regimes for both answerers.}
\label{tab:ablation}
\label{tab:ablation_4om}
\end{table*}

\subsection{Intrinsic-signal gates fail the two-regime test}
\label{sec:intrinsic}
Table~\ref{tab:ablation} (top; Claude-family, one $n{=}100$ subsample, so
indicative) places the intrinsic gates
beside the counterfactual gate. \textbf{Verbalized confidence} is cheapest
($\approx\!1$--$2$ calls/question) but miscalibrated: it trails best-fixed on
\emph{both} regimes (MedQA $0.936$ vs.\ $0.955$, PubMedQA $0.740$ vs.\ $0.840$).
\textbf{Self-consistency} is the \emph{most} expensive ($5$ calls/question) and
\emph{saturates}. Because the model agrees with itself even when wrong, the gate
almost never opens ($1/100$ PubMedQA questions, and on a separate $n{=}50$
diagnostic $17/50$ confidently-wrong questions went undetected). It collapses to
closed-book and trails on PubMedQA by $19$ points ($0.660$ vs.\ $0.850$).
The extra calls do not improve accuracy, and the counterfactual flip gate is the
one gate at best-fixed on \emph{both} regimes (Fig.~\ref{fig:ablation}, App.~\ref{app:extra}).

The pattern replicates entirely within \fmini{} (Table~\ref{tab:ablation},
bottom). Verbalized confidence and self-consistency \emph{collapse to closed-book
on PubMedQA} and lose $\sim\!20$ points to naive retrieval (verbalized $0.570$ vs.\
$0.777$, $b{=}13,c{=}75$, $p{<}10^{-3}$, and self-consistency $0.590$ vs.\ $0.780$,
$b{=}5,c{=}24$, $p{=}0.001$). The flip gate is not significantly
different from best-fixed on either regime (MedQA $0.730$ vs.\ closed-book $0.743$,
$p{=}0.503$, and PubMedQA $0.793$ vs.\ naive $0.780$, $p{=}0.344$). Since the same
failure appears with both answerers, we attribute it to the signals themselves.

\subsection{The answer-flip gate matches best-fixed on both regimes}
\label{sec:flip}
Scaling the flip gate to three subsamples (Table~\ref{tab:flip}, Claude-family)
confirms the pattern. On \textbf{MedQA}, adaptive is \emph{formally equivalent}
to closed-book: McNemar $p{=}1.0$, $d{=}{+}0.000$, and TOST against a
\emph{prespecified} $\pm0.05$ margin rejects non-equivalence at $p{<}10^{-3}$
(also at strict $\pm0.03$, $p{<}10^{-3}$, with $90\%$ CI $[-0.012,+0.012]$,
$n{=}285$), with $16$ retained context tokens/question ($1.5\%$ of naive's). On
\textbf{PubMedQA}, it \emph{beats} closed-book by $+0.170$ (CI
$[+0.123,+0.217]$, $b{=}57,c{=}6$, $p{<}10^{-4}$) and is equivalent to naive
($d{=}{+}0.007$, TOST$_{\pm0.05}$ $p{<}10^{-3}$, $90\%$ CI $[-0.011,+0.024]$) at
$93$ tokens/question ($8.4\%$ of naive's). The mode mix explains why: few MedQA
answers flip, so the gate mostly returns the closed-book answer, while
$\approx\!28\%$ of PubMedQA answers flip and the gate admits context. At $\pm0.05$, all four flip
adaptive-vs-best-fixed comparisons (Claude and \fmini, both regimes) are formally
equivalent. At the stricter $\pm0.03$ margin the two \fmini{} ones are inconclusive
(App.~\ref{app:robust}).

\begin{table}[t]
\centering
\small
\setlength{\tabcolsep}{2.2pt}
\begin{tabular}{@{}lcc@{}}
\toprule
 & MedQA (adv.) & PubMedQA (hungry) \\
\midrule
closed-book & 0.961 & 0.653 \\
naive & 0.967 & 0.821 \\
\textbf{adaptive} & \textbf{0.962} & \textbf{0.823} \\
vs.\ closed & $+0.000$, $p{=}1.0$ & $+0.170$, $p{<}10^{-4}$ \\
\quad discordant $b/c$ & --- & $57/6$ \\
vs.\ naive, TOST$_{.05}$ & $+0.000$, $p{<}10^{-3}$ & $+0.007$, $p{<}10^{-3}$ \\
ctx/q (\% naive) & 16 (1.5\%) & 93 (8.4\%) \\
calls/q & 2.0--2.6 & 2.0--2.6 \\
\bottomrule
\end{tabular}
\caption{Answer-flip gate, three $n{=}100$ subsamples (\textbf{Claude-family}).
Adaptive is formally equivalent to best-fixed on MedQA and beats closed-book on
PubMedQA while retaining a fraction of the final-answer context. ``ctx/q'' counts
only retained context. McNemar is two-sided exact on the
common-answered set. Accuracies are near-identical ($\Delta{\le}0.006$) on the
strict all-conditions intersection ($n{=}270$/$296$).}
\label{tab:flip}
\end{table}

\paragraph{How much is there to win?} We report a per-question admit/withhold
\emph{skyline oracle}: correct iff \emph{either} admitting the full pool
\emph{or} withholding it would be correct (\fmini, seed-keyed). It reaches
$0.773$ on MedQA and $0.823$ on PubMedQA, leaving best-fixed headroom of
$3.0$ and $4.3$ points. The flip gate, \emph{without knowing the regime},
recovers $30.8\%$ of PubMedQA headroom (adaptive $0.793$ vs.\ best-fixed $0.780$,
oracle $0.823$) and is within MedQA noise (residual regret $0.043$). The always-on
filter recovers $53.8\%$ of PubMedQA headroom. Remaining points need actions
\emph{beyond} admit-or-withhold. A single throttled gpt-4o probe suggests adverse-regime parity
\emph{does not transfer to every answerer} ($0.820$ vs.\ closed-book $0.910$,
$p{=}0.004$). We treat it as a caution (App.~\ref{app:gpt4o}).

\subsection{Isolating the movement trigger from the evaluator filter}
\label{sec:isolation}
The flip gate couples a binary \emph{movement trigger} with a downstream
\emph{evaluator filter}. On \fmini{} (Table~\ref{tab:isolation}) we compare
\textbf{trigger-only} (on a flip, admit the \emph{full} unfiltered pool),
\textbf{filter-only} (always filter, ignoring the trigger), and an
\textbf{exposure-matched random trigger} (fire the filter on random questions at
the observed flip rate, $0.13$ on MedQA and $0.32$ on PubMedQA). In the
\textbf{evidence-hungry} regime, replacing the flip trigger with the random trigger
lowers accuracy from $0.793$ to $0.653$ ($-0.14$ vs.\ flip, $b{=}53,c{=}11$,
$p{\approx}10^{-7}$, and $-0.127$ below best-fixed, $p{<}10^{-5}$). Context counts are
identical, so the loss comes from which questions receive context. In the
\textbf{context-adverse} regime the filter matters most. Trigger-only is
worst ($0.707$, $-0.037$ below best-fixed, $p{=}0.099$, and trending below flip,
$b{=}10,c{=}3$, $p{=}0.092$) because flips feed the raw distractor-laden pool to
the answer window. The random trigger is harmless there ($0.757$), since MedQA's
low flip rate admits little and the filter cleans it. Always-on filtering nearly
matches flip ($0.717$/$0.800$) but pays filter-plus-context cost on \emph{every}
question ($334$/$362$ vs.\ $49$/$117$ tokens). Dropping either component costs accuracy or
context on at least one regime.

\begin{table}[t]
\centering
\small
\setlength{\tabcolsep}{3.5pt}
\begin{tabular}{@{}lccr@{}}
\toprule
Variant & MedQA & PubMedQA & ctx/q \\
\midrule
\textbf{flip (full)} & \textbf{0.730} & \textbf{0.793} & \textbf{49,\,117} \\
trigger-only (no filter) & 0.707 & 0.777 & 149,\,352 \\
filter-only (always)     & 0.717 & 0.800 & 334,\,362 \\
random trigger (matched) & 0.757 & 0.653 & 69,\,117 \\
\bottomrule
\end{tabular}
\caption{Flip-gate isolation (\fmini, three pooled $n{=}100$ subsamples).
Best-fixed: closed-book on MedQA ($0.743$), naive on PubMedQA ($0.780$). The
\emph{trigger} is decisive on the hungry regime (random trigger loses $14$
points, $p{\approx}10^{-7}$), the \emph{filter} on the adverse regime (removing
it is worst). ``ctx/q'': retained tokens (MedQA,\,PubMedQA).}
\label{tab:isolation}
\end{table}

\subsection{Movement predicts context's magnitude, not its sign}
\label{sec:c1}
Pooling three subsamples ($n{=}300$, \fmini), logit-shift movement strongly
predicts benefit on \textbf{PubMedQA}: Pearson $r(m,\Delta\text{correct}){=}{+}0.515$
($p{<}10^{-20}$, $\Delta\text{correct}\in\{-1,0,+1\}$). Low-movement questions
($m<0.05$) gain little ($+0.02$), while high-movement ones ($m>0.50$) rise from $0.191$
to $0.777$ (a $+0.585$ swing). On \textbf{MedQA} the correlation
\emph{reverses}: $r{=}{-}0.201$ ($p{<}10^{-3}$), and high-movement questions get
\emph{worse} by $0.190$. Here movement often means a distractor moved a correct
answer. (Pearson $r$ is on the \emph{signed} correctness change. Single-seed
values are similar but larger, $r{=}{+}0.566$ / $-0.316$ on seed~1.)

\paragraph{Matched-pool control: the sign tracks evidence quality.}
We swap pool composition while holding the dataset fixed (\fmini, three
subsamples). Removing PubMedQA's gold abstract changes the correlation from
$+0.515$ to $-0.338$ and turns the regime adverse (naive $-$ closed-book:
$+0.210\!\to\!-0.110$). Injecting a single synthesized correct-option support
passage into MedQA changes it from $-0.201$ to $+0.817$ and turns it
evidence-hungry ($-0.030\!\to\!+0.150$). We use these runs for the
\emph{sign flip and regime change}, since MedQA$+$gold is an oracle-strong synthetic upper
bound (the passage names no option letter and does not quote the option). Of the two,
only PubMedQA$-$gold is fully naturalistic.

\begin{figure}[t]
\centering
\includegraphics[width=0.8\linewidth]{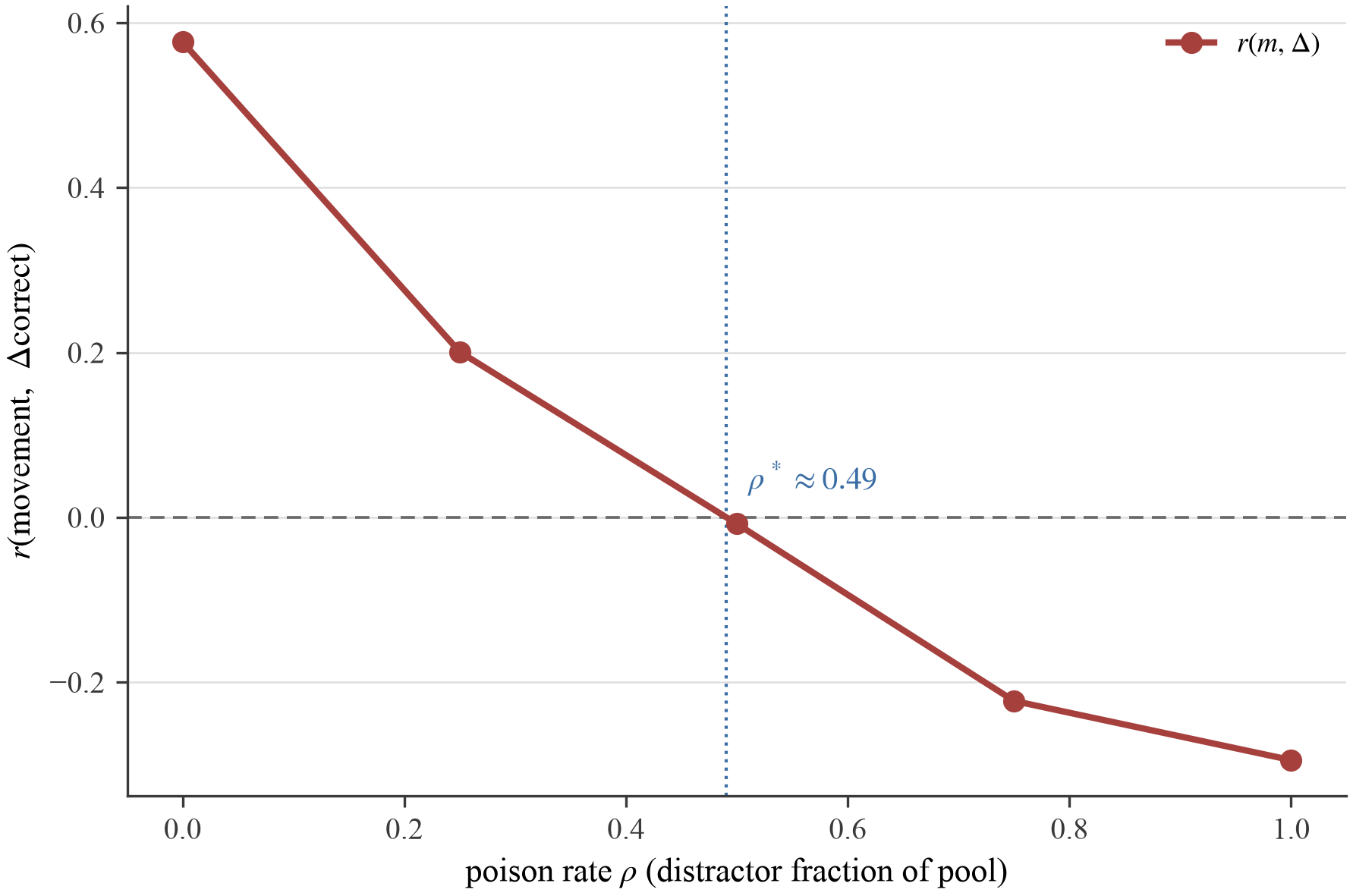}
\caption{Poison-rate sweep (PubMedQA, \fmini, $K{=}4$, $n{=}300$/rate). The signed
correlation between answer-movement and context's effect on correctness decreases
monotonically with the distractor fraction $\rho$, crossing zero at
$\rho^\star\!\approx\!0.49$. Support passages are real gold-abstract chunks (no
synthesis), so this is the fully naturalistic, continuous form of the matched-pool
double dissociation.}
\label{fig:poison}
\end{figure}

\paragraph{A controlled regularity: the poison-rate sweep.}
\label{sec:poison}
Next we make the sign continuous with \emph{real} evidence throughout. Within PubMedQA, fix
$K{=}4$ and sweep the \emph{poison rate} $\rho\in\{0,0.25,0.5,0.75,1\}$:
$\lfloor\rho K\rfloor$ slots hold topically-retrieved textbook distractors and the
rest hold \emph{real} support (the gold abstract chunked into $K$ contiguous
sentence groups). Gold chunks and distractors are fixed per question across
$\rho$, so raising $\rho$ only \emph{replaces} support ($n{=}300$ per rate,
\fmini). As $\rho$ rises, $r(m,\Delta\text{correct})$ falls monotonically from
$+0.58$ through $\approx 0$ near $\rho{=}0.5$ to $-0.29$, with endpoints
bootstrap-CI-separated from zero ($[{+}0.42,{+}0.72]$, $[{-}0.46,{-}0.13]$,
App.~\ref{app:poison}). Net benefit tracks it ($+0.21\!\to\!-0.09$,
Fig.~\ref{fig:poison}). Interpolating between rates puts the zero crossing at
$\rho^\star\!\approx\!0.49$, which we call the answerer's \emph{distractor
tolerance}. Movement predicts benefit below this rate and harm above it, while $m$
has the same magnitude on either side, so no monotone function of movement can
tell the two sides apart. The estimate
covers \emph{one} dataset, one answerer, and $K{=}4$.

\emph{Length control.} Retrieved distractors exceed gold chunks (median $129$ vs.\
$44$ words), so pool length covaries with $\rho$ (Pearson $+0.83$). A
\emph{length-matched} sweep truncating every distractor to its pool's median
gold-chunk length ($1{,}500$ fresh calls, distractor median $38$ vs.\ gold $44$)
\emph{eliminates} this covariance (now $-0.23$), yet the trend is nearly
unchanged. $r(m,\Delta)$ falls monotonically from $+0.58$ to $-0.42$ (endpoints
CI-separated), net benefit goes from $+0.21$ to $-0.10$, and $\rho^\star\!\approx\!0.51$
vs.\ $0.49$. Since the residual length--$\rho$
correlation is slightly negative, pure length dilution would predict the opposite
trend, so the gross length disparity does not explain the reversal. Truncation may reduce distractor
\emph{potency}, and it does not match full length distributions
(App.~\ref{app:lendiag}).

\subsection{Grounding helps when evidence-hungry and is uninformative when adverse}
\label{sec:c2}
With \fmini{} (grounded gate over \textbf{eight subsamples}, $n{=}800$ pooled,
$557$--$609$ distinct questions, and logit-shift and flip over three, $n{=}300$,
Table~\ref{tab:c2}), grounded is not significantly different from best-fixed in
either regime (MedQA $0.730$ vs.\ $0.749$, $p{=}0.105$, PubMedQA $0.757$ vs.\
$0.766$, $p{=}0.371$). Raw logit-shift is worse on MedQA ($0.693$,
$p{=}0.020$), although the paired MedQA grounded-vs.-logit-shift test is non-significant, and
flip remains the most accurate and cheapest gate.

\begin{table}[t]
\centering
\small
\footnotesize
\setlength{\tabcolsep}{3pt}
\begin{tabular}{@{}lccr@{}}
\toprule
Gate & MedQA & PubMedQA & ctx/q \\
\midrule
logit-shift & 0.740/0.710/\textbf{0.693} & 0.567/0.777/\textbf{0.780} & 232,\,394 \\
grounded    & 0.749/0.729/\textbf{0.730} & 0.549/0.766/\textbf{0.757} & 104,\,366 \\
\textbf{flip} & 0.743/0.710/\textbf{0.730} & 0.570/0.780/\textbf{0.793} & \textbf{49,\,117} \\
\bottomrule
\end{tabular}
\caption{Gate comparison on \fmini{} (closed/naive/\textbf{adaptive}). Exact
paired McNemar vs.\ the stronger fixed baseline: logit-shift \emph{worse} on
MedQA ($p{=}0.020$), grounded n.s.\ ($p{=}0.105$, $0.371$), flip n.s.\
($p{=}0.503$, $0.344$). Grounded pooled over \textbf{eight} subsamples
($n{=}800$), others over three ($n{=}300$).}
\label{tab:c2}
\end{table}

\paragraph{Reliability audit.} Among moved questions, does groundedness $g$
identify trustworthy movement (Table~\ref{tab:reliability})? When
evidence-hungry, yes: $r(g,\text{benefit}){=}{+}0.23$ ($p{<}10^{-3}$, $n{=}295$),
and the $246$ questions with $g\ge0.9$ ($175$ distinct qids) gain $+0.602$
($0.772$ vs.\ $0.171$, $b{=}165,c{=}17$, $p{<}10^{-3}$), which survives collapsing
to unique qids. When adverse, $g$ is \emph{uninformative}: over $n{=}193$ moved
questions $r{=}{-}0.04$ ($p{=}0.60$), and the $g\ge0.9$ bin is not significant
($-0.109$, $b{=}13,c{=}20$, $p{=}0.30$, $n{=}64$). An earlier small sample
($n{=}67$) had suggested a strong MedQA \emph{inversion}
($r{=}{-}0.19$, high-$g$ bin $-0.30$), which the larger sample does not support. An exact-probe recomputation removing
call-to-call nondeterminism agrees (PubMedQA high-$g$ $+0.565$,
$p{\approx}5\times10^{-10}$, MedQA $r{=}{-}0.05$, n.s.). An independent
leave-one-out (LOO) stability estimator correlates better with benefit but still
does not solve MedQA (App.~\ref{app:loo}).

\begin{table}[t]
\centering
\small
\setlength{\tabcolsep}{3pt}
\begin{tabular}{@{}llrcl@{}}
\toprule
Regime & $g$ bin & $n$ & keep / trust & benefit \\
\midrule
MedQA & $[0,0.5)$ & 118 & 0.466 / 0.415 & $-0.051$ \\
(adverse) & $[0.5,0.9)$ & 11  & 0.545 / 0.545 & $+0.000$ \\
                & $[0.9,1]$ & 64  & 0.594 / 0.484 & $-0.109$ (n.s.) \\
\addlinespace
PubMedQA & $[0,0.5)$ & 34 & 0.353 / 0.500 & $+0.147$ \\
(hungry)  & $[0.5,0.9)$ & 15  & 0.267 / 0.600 & $+0.333$ \\
                & $[0.9,1]$ & 246 & 0.171 / 0.772 & $\mathbf{+0.602}$ \\
\bottomrule
\end{tabular}
\caption{Reliability audit among \emph{moved} questions ($m\ge\tau_m$): benefit
of trusting context (with-context minus keep-parametric accuracy) by groundedness
$g$ (\fmini, eight subsamples). Strong when hungry (high-$g$ $p{<}10^{-3}$) and
uninformative when adverse ($r{=}{-}0.04$, $p{=}0.60$, high-$g$ McNemar
$p{=}0.30$, $n{=}64$).}
\label{tab:reliability}
\end{table}

\subsection{Comparison to practical adaptive baselines}
\label{sec:baselines}
On the same logprob answerer (\fmini, $n{=}300$/regime, native pools,
Table~\ref{tab:baselines}), \emph{CAD}~\citep{cad} applies our influence
contrast \emph{unconditionally},
$p_{\mathrm{cad}}(y)\propto p(y\mid q,c)^{1+\alpha}/p(y\mid q)^{\alpha}$. When
evidence-hungry this costs little ($-0.017$/$-0.023$ at $\alpha{=}0.5$/$1.0$,
$p{=}0.23$/$0.12$). When adverse the harm is \emph{monotone in amplification} and
\emph{significant} ($-0.050$, $p{=}0.028$ and $-0.080$, $p{=}0.0018$), because CAD
assumes reliability is one. A \emph{retrieval-score threshold} (admit iff top cosine
$\ge\tau$) ties best-fixed at a test-optimistic, degenerate $\tau$, but with
held-out tuning (nested GroupKFold(5) by qid) it \emph{loses} on MedQA ($0.707$, $-0.016$)
and recovers $0.773$ on PubMedQA (robust $\tau{=}0.40$). Neither a relevance score nor movement magnitude indicates whether context
will help or hurt. The influence-only movement gate ties best-fixed when context
helps ($+0.000$, $b{=}c{=}0$) but trails it when context hurts ($-0.033$,
$p{=}0.099$). The margin for MUG is also small (flip gains at most $+0.017$ over
naive), but the standard adaptive baselines we tested do worse, and CAD fails in
the adverse regime as its unit-reliability assumption predicts.

\begin{table}[t]
\centering
\small
\setlength{\tabcolsep}{2pt}
\begin{tabular}{@{}lcccc@{}}
\toprule
Method & MedQA & $\Delta$ & PubMedQA & $\Delta$ \\
\midrule
best-fixed              & 0.723 & ---     & 0.773 & ---     \\
CAD ($\alpha{=}0.5$)    & 0.673 & $-0.050$ & 0.757 & $-0.017$ \\
CAD ($\alpha{=}1.0$)    & 0.643 & $-0.080$ & 0.750 & $-0.023$ \\
thresh.\ (test-opt.) & 0.723 & $+0.000$ & 0.773 & $+0.000$ \\
thresh.\ (held-out) & 0.707 & $-0.016$ & 0.773 & $+0.000$ \\
movement (MUG) & 0.690 & $-0.033$ & 0.773 & $+0.000$ \\
\textbf{flip} (x-ref)   & \textbf{0.730} & --- & \textbf{0.793} & --- \\
\bottomrule
\end{tabular}
\caption{Practical adaptive baselines (\fmini, $n{=}300$/regime, native pools).
$\Delta$: accuracy minus best-fixed (MedQA closed-book $0.723$, PubMedQA naive
$0.773$). CAD hurts most when adverse ($p{=}0.028$/$0.0018$). The retrieval
threshold is shown at its test-optimal $\tau$ (upper bound) and a held-out $\tau$.
Flip is cross-referenced from Table~\ref{tab:c2} (different, evaluator-filtered
answerer, see Table~\ref{tab:provenance}).}
\label{tab:baselines}
\end{table}

\subsection{Reliability estimation is the bottleneck}
\label{sec:bottleneck}
\label{sec:learned}
\label{sec:oracle}
\paragraph{Learned signed-utility gate.} We then fit a
gradient-boosted predictor of signed $\Delta\text{correct}$, trained on both
pooled regimes and scored under GroupKFold(5) by qid ($n{=}600$), admitting iff
predicted utility is positive (App.~\ref{app:learned}). Reliability features
improve the \emph{two-regime min-$\Delta$} (the smaller per-regime gain over
best-fixed) from $-0.057$ (influence only) to $-0.023$, and the
\emph{parameter-free} factored form $\hat u=m(2r-1)$ with $r$ = LOO stability ties
best-fixed on PubMedQA ($0.773$) and matches the learned model on MedQA
($0.693$). But \emph{no} learned gate reaches min-$\Delta\ge0$: every variant is
about two points below best-fixed when adverse ($0.703$ vs.\ $0.723$), the
five-fold spread is entirely negative (best $-0.049\pm0.046$), and the filtered
flip gate still beats them.

\paragraph{Form vs.\ estimation.} Is the form $m(2r-1)$ inadequate, or is $r$
unestimable? Setting an \emph{oracle} $r^\star{=}1$ exactly when admitting does
not hurt makes the gate \emph{identical by construction} to the admit/withhold
oracle: it recovers $100\%$ of headroom on both regimes (MedQA
$0.723\!\to\!0.757$, PubMedQA $0.773\!\to\!0.813$, Table~\ref{tab:oracle}). Since
$r^\star$ is defined from the outcome, this bound holds by definition and shows
that the form itself can express the routing ceiling. By comparison, the
\emph{self-dual} estimators, which are computed by the same model the context is
meant to protect, recover $0\%$ or \emph{negative} fractions in the adverse regime
($g$ and LOO both $-90\%$), and LOO recovers $0\%$ when hungry. A
noise-tolerance analysis (App.~\ref{app:noise}) degrades the oracle to measure
difficulty. Under i.i.d.\ label noise, breaking even requires sign
accuracy $\approx\!67\%$/$\approx\!86\%$ on MedQA/PubMedQA (their headroom is
tiny) but $\approx\!55\%$ on the pooled poison mixture ($10.2$-point
headroom). Adversarial noise raises these to $\approx\!0.94$/$0.94$/$0.86$.

\begin{table}[t]
\centering
\small
\setlength{\tabcolsep}{3pt}
\begin{tabular}{@{}lcccc@{}}
\toprule
Reliability $r$ & \multicolumn{2}{c}{MedQA} & \multicolumn{2}{c}{PubMedQA} \\
 & acc & \% rec. & acc & \% rec. \\
\midrule
best-fixed$\to$oracle & \multicolumn{2}{c}{$0.723\!\to\!0.757$} & \multicolumn{2}{c}{$0.773\!\to\!0.813$} \\
\midrule
oracle $r^\star$ (by constr.) & 0.757 & $100\%$  & 0.813 & $100\%$ \\
groundedness $g$          & 0.693 & $-90\%$  & 0.757 & $-42\%$ \\
LOO stability             & 0.693 & $-90\%$  & 0.773 & $0\%$   \\
magnitude-only (opt.\ $\tau$) & 0.720 & $-10\%$ & 0.773 & $0\%$ \\
\bottomrule
\end{tabular}
\caption{Oracle-reliability bound for $\hat u{=}m(2r{-}1)$ (\fmini,
$n{=}300$/regime). The $r^\star$ row is defined from the outcome and reproduces
the admit/withhold oracle \emph{by construction}. It is not comparable
row-for-row with the decision-time estimators below. ``\% rec.'': fraction of
oracle headroom recovered.}
\label{tab:oracle}
\end{table}

\paragraph{Supervision and a non-oracle $\hat\rho$.} \label{sec:supervised}\label{sec:rhohat}
Supervised estimators of $r^\star$ over all inference-time features (grouped,
out-of-fold, 20 repeated splits, App.~\ref{app:supervised}) still fail on the
natural regimes ($-16\%$ to $-20\%$ of headroom, gradient-boost $-15.8\%$ on
PubMedQA). A pivotal-question breakdown shows why: every self-dual estimator scores
\emph{hurt-accuracy} $0.00$, so no context-hurts question is caught. On the poison
mixture, gradient boosting clears best-fixed ($+16.2\%$, band $[+10.1,+21.9]$), but
only through a movement$\times$regime interaction with the ground-truth rate
$\texttt{n\_distract}{=}4\rho$ (the rate alone gives $0\%$, and within fixed $\rho$
the result is $-17\%$ to $-53\%$). Replacing that oracle with inference-time
\emph{retrieval geometry} (pool coherence and query alignment, App.~\ref{app:rhohat})
tracks the rate (Spearman $+0.73$), and geometry$+$movement recovers $+14.2\%$
$[+7.8,+19.3]$. Under a length-matched control it still recovers $+13.0\%$
$[+5.1,+20.8]$ but sits strictly below the oracle-provenance ceiling (paired gap
$-12.9\%$ $[-22.6,-5.1]$). Trained on the mixture, it does \emph{not} route the
natural regimes (admit-rate $0.99$/$1.00$ for GBM, $0.01$/$0.05$ for logistic).

\subsection{Cost accounting}
\label{sec:cost}
The headline efficiency numbers count only \emph{retained final-answer context}.
An end-to-end input-token accumulator over all probe and answer calls
(Table~\ref{tab:cost}, \fmini, $n{=}50$) shows the gates \emph{increase} total
input to $1.36$--$1.48\times$ naive's. Flip retains $5$--$12\%$ of naive's
context in the final answer window (grounded retains $7\%$ and $36\%$), so flip's
final context shrinks $8$--$20\times$ while aggregate input grows by roughly half.
These \fmini{} percentages are a different answerer from the Claude-family
$1.5$--$8.4\%$ in Table~\ref{tab:flip}. This helps when final context is scarce
or expensive (e.g., a costly final model behind a cheap gate) and is a net loss
when every token read costs the same. Token counts use a
\texttt{len}/4 proxy that overcounts real BPE tokens by $\sim\!10\%$, and the
retained-context percentages are invariant to this correction
(App.~\ref{app:cost}).

\begin{table}[t]
\centering
\small
\setlength{\tabcolsep}{3pt}
\begin{tabular}{@{}llccc@{}}
\toprule
Regime & Cond. & calls/q & e2e input & retained \\
\midrule
MedQA & closed-book & 1.00 & 259  & 0 \\
      & naive       & 1.00 & 1339 & 1061 \\
      & flip        & 2.24 & 1825 ($1.36\times$) & 50 \\
      & grounded    & 2.20 & 1848 ($1.38\times$) & 72 \\
\addlinespace
PubMedQA & closed-book & 1.00 & 81   & 0 \\
         & naive       & 1.00 & 1173 & 1074 \\
         & flip        & 2.64 & 1732 ($1.48\times$) & 126 \\
         & grounded    & 2.44 & 1741 ($1.48\times$) & 388 \\
\bottomrule
\end{tabular}
\caption{Measured end-to-end input cost (\fmini, $n{=}50$). ``e2e input'' sums
input tokens over \emph{all} probe and answer calls, and ``retained'' is context
reaching the final answer. Gates shrink final-answer context while total input rises.}
\label{tab:cost}
\end{table}

% ===========================================================================
\section{Discussion}
% ===========================================================================
Flip-triggered filtered re-answering is equivalent to the best fixed policy
under the prespecified $\pm0.05$ TOST margin on two opposite regimes, without
being told the regime and while retaining a small fraction of the final-answer
context. Best-fixed is itself within $3.0$/$4.3$ points of the admit/withhold
oracle, and we expect the two-regime test to be useful for evaluating other
gates. Self-consistency was both the most expensive gate and the least accurate,
because repeated samples add little information when the model agrees with
itself even when wrong.

The oracle analysis shows that the factored form could reach the admit/withhold
ceiling given a good estimate of $r$. We did not find one. Every self-dual
estimator misses all of the context-hurts pivotal questions, and the geometry
estimator does not transfer, so a non-oracle, non-self-dual estimator of $r$ is
still needed. Companion work studies serving MUG as a deployed
system~\citep{anon2027serving} and argues that answer movement measures evidence
\emph{influence}, which is a separate property from evidence
\emph{support}~\citep{anon2027influence}.

% ===========================================================================
\section{Conclusion}
% ===========================================================================
Context engineering should be governed by \emph{marginal utility}, not query
relevance or uncertainty alone. Flip-triggered filtered re-answering is equivalent
to the best fixed policy (within $\pm0.05$) on two opposite regimes at once while
retaining a small fraction of the final-answer context. Our results are consistent
with splitting context value into influence, which is cheap to measure, and
reliability, which no estimator we tested recovered in a way that transfers. The
\emph{self-dual} estimators, where the model being protected also produced the
estimate, miss the context-hurts questions on the natural regimes, and retrieval
geometry helps only inside the poison construction. The next step is to test
signals from outside that model: external or cross-model verifiers,
provenance-aware reliability, and cross-model leave-one-out stability, evaluated
against the noise-tolerance target we give here.

% ===========================================================================
\section*{Limitations}
\label{sec:limits}
% ===========================================================================
\emph{Statistical:} the adverse-regime reliability audit is a null result ($n{=}193$,
$r{=}{-}0.04$, $p{=}0.60$). Groundedness carries no usable signal there, which is
different from saying it hurts. An earlier $n{=}67$ sample suggested an inversion
that regressed to null, and we pool near-disjoint subsamples instead of running true
replications. We back the flip equivalence with prespecified TOST and an intersection-only
recomputation (Table~\ref{tab:flip}) but do not correct for multiple comparisons,
so secondary $p$-values are descriptive. We assume, without establishing it, that
failed API calls are missing at random. Thresholds $\tau_m,\tau_g$ were set on pilot
questions without a formal development split. \emph{Design:} the regimes use
different pools (PubMedQA has an oracle gold abstract and MedQA has none), so
``evidence-hungry'' partly measures the value of oracle evidence. The matched-pool
control flips the sign in both directions, but synthesized MedQA gold is
oracle-strong. In the poison sweep, distractors are longer than gold chunks
(length--$\rho$ Pearson $+0.83$). The length-matched sweep ($1{,}500$ fresh calls)
removes this covariance (to $-0.23$) and leaves the trend nearly unchanged
($\rho^\star\!\approx\!0.51$ vs.\ $0.49$), though truncation equalizes word count
without matching the full length distribution and may reduce distractor potency.
$\rho^\star$ is measured for one dataset, one answerer, and one pool size. The
geometry estimator $\hat\rho$ is a construction-specific proxy that does not
transfer. \emph{Model scope:} the flip/cost headline (Table~\ref{tab:flip}) uses a
Claude-family model while mechanistic results use \fmini{} (log-prob gates need
token log-probs, which Claude does not expose). We replicate the ablation within
\fmini{} (Table~\ref{tab:ablation}), and a rate-limited gpt-4o probe shows the flip
gate's adverse-regime parity can erode, so conclusions should be carried across
model families with care. All answerers are proprietary API models whose versions may change.
\emph{Metric:} tokens are a \texttt{len}/4 proxy (overcounting BPE by
$\sim\!10\%$). The cost advantage applies to retained context only. End-to-end
input is $1.36$--$1.48\times$ naive (Table~\ref{tab:cost}), so ``cheaper'' holds
only for a cheap-gate/expensive-final cascade. \emph{Generality:} both benchmarks are medical, English, and
(near-)multiple-choice, making influence cheap to measure as total variation over
a few answer letters. Extending movement to free-form generation is open.
\emph{Toward a signed gate:} because $g\in[0,1]$, the multiplicative $u{=}m\cdot g$
can attenuate influence but cannot invert it, which the adverse regime would
require. The signed $\hat u{=}m(2r{-}1)$ is competitive with an unrestricted
learned model, but $n{\approx}600$ does not clear the adverse regime. Future work should
scale the logs to $n{\approx}2$--$5$k and use signals not produced by the model
under attack (external/cross-model verifiers, retrieval provenance, LOO
stability).

\section*{Ethical Considerations}
This work studies medical question answering as a testbed for context admission.
None of the systems evaluated is intended or validated for clinical use: even the
best gate answers a substantial fraction of questions incorrectly, and
retrieval-induced errors (a distractor overriding a correct answer) are
the failure mode we document. Outputs must not inform diagnosis or treatment. We
use only public benchmarks with no patient-identifiable data: MedQA~\citep{medqa}
and PubMedQA~\citep{pubmedqa} (both released under the MIT license) and the MedRAG
Textbooks retrieval corpus (derived from the MedQA textbook collection and
distributed for research use). Our use is consistent with their research intent.
All answerers (a Claude-family model, \fmini, gpt-4o) were accessed through
commercial LLM APIs under their terms of service. No human subjects or
annotators were involved. Released logs contain only benchmark questions and
model outputs. AI assistants were used for coding, running experiments, and drafting and editing text. The author reviewed all content and takes full responsibility for it.

\bibliography{refs}

\appendix

\section{Statistical protocol details}
\label{app:stats}
Seeds draw \emph{largely-disjoint} question sets: pooling three subsamples yields
$269$--$282$ distinct questions (pairwise overlap $2$--$12$), so they are not replications.
Pooling eight subsamples yields $557$--$609$ distinct questions out of $800$
observations (pairwise overlap up to $18$). We therefore avoid claiming
seed-level replication stability. Since some qids recur, pooled McNemar $n$
slightly overstates independent questions. We report pooled observation counts
and, where relevant, verify results after collapsing to unique qids. For flagship
PubMedQA flip and reliability effects, discordant splits are so lopsided
($b{=}57,c{=}6$ and $b{=}165,c{=}17$) that dropping the $\le\!18$ overlapping
observations cannot change significance. Failed API calls (empty ``None''
choices) can drop different questions by condition, so we report per-condition
None-rates and headline intersection-only $n$. We assume, without establishing it,
that failures are missing at random.

\section{Provenance of headline results}
\label{app:provenance}
Table~\ref{tab:provenance} records, for each headline number, the answerer used, the
number of subsamples and pooled $n$, the count of \emph{unique} questions (pooled $n$
overstates independent questions because subsamples partly overlap), and whether any
threshold was tuned or inspected on the evaluation data. The flip gate is measured on an
evaluator-\emph{filtered} answerer (\texttt{answer\_with\_conf}, up to $24$ tokens),
whereas CAD, the retrieval threshold, and the movement gate are measured on a native
logprob answerer (\texttt{answer\_dist}, $3$ tokens). Rows sharing an answerer are
directly comparable. The flip row in Table~\ref{tab:baselines} is a cross-answerer
reference and should not be read as a same-answerer $\Delta$.

\begin{table*}[h]
\centering
\small
\begin{tabularx}{\linewidth}{@{}Xlccc@{}}
\toprule
Result & Answerer & subs.\,/\,$n$ & uniq.\,qids & Tuned? \\
\midrule
flip gate (Table~\ref{tab:flip}, Claude) & filtered & $3/300$ & $269$--$282$ & no \\
flip gate (\fmini) & filtered & $3/300$ & $300$ & no \\
grounded / reliability (Table~\ref{tab:c2}) & filtered & $8/800$ & $557$--$609$ & $\tau$ fixed \\
CAD, retrieval, movement (Table~\ref{tab:baselines}) & logprob & $3/300$ & $300$ & CAD no; ret.\ $\tau$ tuned \\
retrieval-thresh (held-out $\tau$) & logprob & $3/300$ & $300$ & nested-CV \\
learned gate (Table~\ref{tab:learned}) & logprob feats & $6/600$ & $\le\!600$ & GBM fixed \\
poison sweep (\S\ref{sec:poison}) & logprob & $3/300$ & $300$ & no \\
length-matched poison sweep (\S\ref{sec:poison}) & logprob & $3/300$ & $300$ & no \\
\bottomrule
\end{tabularx}
\caption{Provenance of headline results. ``Answerer'': filtered $=$ evaluator-filtered
re-answering; logprob $=$ native option-letter logprobs. ``Tuned?'': whether any
threshold/hyperparameter was chosen or inspected on eval data.}
\label{tab:provenance}
\end{table*}

\section{Marginal-utility evaluator}
\label{app:evaluator}
The flip gate's evaluator is a single JSON-returning LLM call prompted with a
\emph{marginal-utility} instruction (keep only passages that bear on the answer,
biased toward minimalism because redundant context can hurt a strong model): given
the question and the numbered candidate pool it returns
\texttt{\{needs\_context, keep:[ids], decisive\_sentence:\{id: verbatim\}\}}, and
we materialize the kept ids (optionally compressed to the single decisive
sentence) as the final-answer context. This is the ``filter'' whose contribution
is isolated in \S\ref{sec:isolation}. Every question costs two probe calls
(closed-book and full-pool). A flip adds two more, the evaluator call and the
re-answer on the filtered context, so the compound pipeline averages $2$--$2.6$
calls/question.

The grounded gate has three modes: \emph{closed-book} when $m<\tau_m$,
\emph{grounded-shift} when $m\ge\tau_m,\,g\ge\tau_g$, and \emph{ungrounded-keep}
when $m\ge\tau_m,\,g<\tau_g$.

\section{Accuracy versus gate cost}
\label{app:extra}
\begin{figure}[h]
\centering
\includegraphics[width=\linewidth]{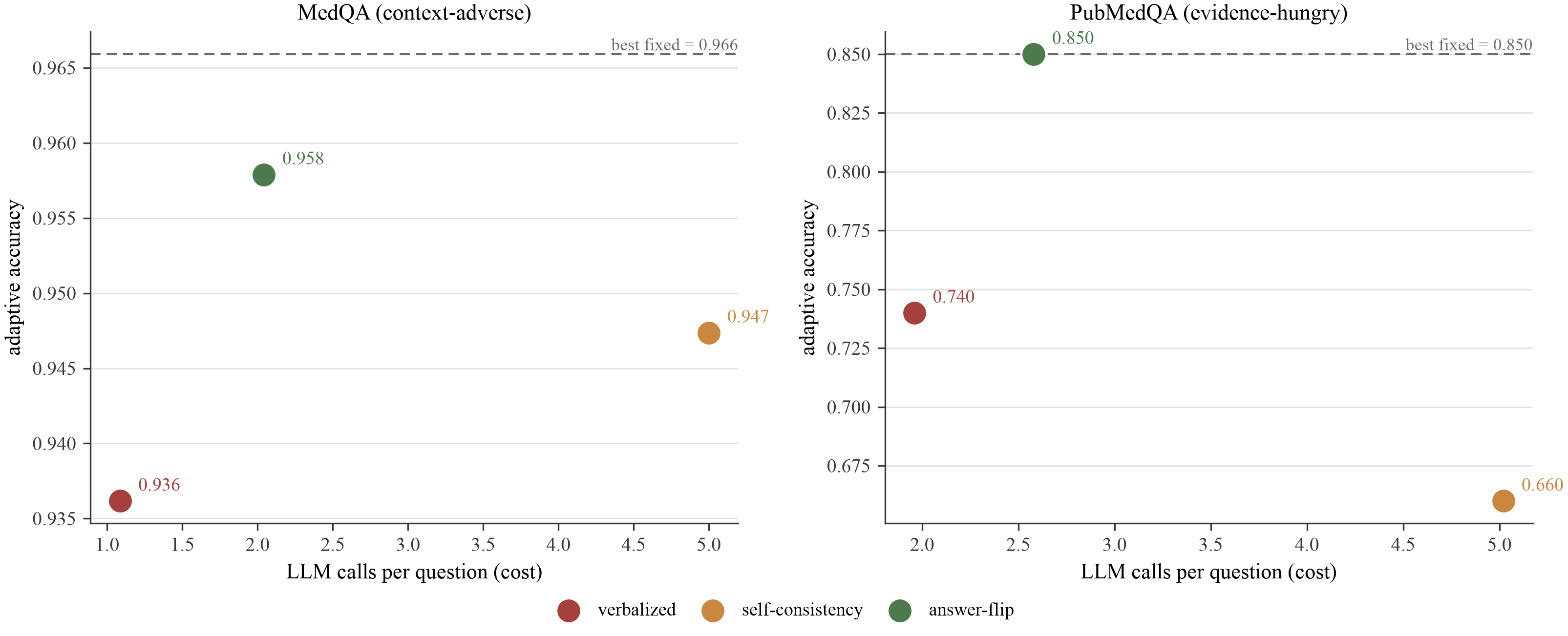}
\caption{Adaptive accuracy versus gate cost (LLM calls/question) for the three
gates on both regimes (\textbf{Claude-family answerer}, matching
Table~\ref{tab:ablation}, top. The pattern replicates within \fmini, bottom). The
dashed line marks the best fixed policy per regime. Self-consistency is the most
expensive yet trails on the evidence-hungry regime. Only the moderately priced
counterfactual flip gate sits at the best-fixed line on both. The \emph{signal
measured} matters more than the sampling budget.}
\label{fig:ablation}
\end{figure}

Figure~\ref{fig:ablation} plots the Claude-family ablation of
Table~\ref{tab:ablation} (top) against gate cost.

\section{Robustness of the equivalence claims}
\label{app:robust}
Two checks guard against artifacts. \emph{Differential dropout:} recomputing every
cell of Tables~\ref{tab:flip}, \ref{tab:ablation} (bottom), and \ref{tab:c2} on the
strict set answered under \emph{all} conditions changes no \fmini{} number (zero
dropout, $n{=}300$/$800$ observations intact) and moves Claude cells by at most
$0.006$, so the None-rate asymmetry does not bias the comparison.
\emph{Equivalence vs.\ non-significance:} every ``matches best-fixed'' claim uses
a TOST against a prespecified margin. A non-significant $p$-value alone is never
used. At
$\pm0.05$, all four flip adaptive-vs-best-fixed comparisons (Claude and \fmini,
both regimes) are formally equivalent. At the stricter $\pm0.03$, only the two Claude
comparisons remain equivalent, while the \fmini{} ones are inconclusive
($d{=}{-}0.013$/${+}0.013$, TOST $p{=}0.13$/$0.06$).

\section{gpt-4o single-seed probe (full detail)}
\label{app:gpt4o}
We attempted a gpt-4o robustness run but the Copilot API rate-limits gpt-4o as a
utility model. Only one condition completed cleanly (flip on MedQA, one $n{=}100$
seed) before throttling corrupted the rest, so we report it only as a probe.
On gpt-4o, closed-book MedQA accuracy is $0.910$ (a near-ceiling answerer,
unlike \fmini's $0.74$), and here the flip gate \emph{underperforms}
best-fixed: adaptive $0.820$ vs.\ closed-book $0.910$ ($b{=}0,c{=}9$, $p{=}0.004$). We
resist a tidy mechanistic story: a ``near-ceiling'' explanation is not supported,
because the Claude-family answerer has an even higher closed-book MedQA accuracy
($0.961$) yet flip holds parity there. Our reading is narrower: on this one
gpt-4o subsample the flip gate's imperfect filter admitted a few damaging passages and
lost ground on the adverse regime. Whether the difference is driven by gpt-4o's
distractor susceptibility, its calibration, or subsample noise cannot be resolved from
a single throttled seed. So the flip gate's parity on the adverse regime is
model-dependent.

\section{Additional reliability analyses}
\label{app:loo}
\paragraph{The audit survives an exact-probe recomputation.} Because the audit
compares with-context and separately elicited closed-book answers, ``benefit''
could include call-to-call nondeterminism. We re-ran the grounded gate logging the
\emph{exact} probe answers that produced each question's movement $m$ and
groundedness $g$ (tag \texttt{\_4omprb}, three subsamples), then recomputed the
audit from them. In the evidence-hungry regime, groundedness remains strong: among
the $92$ moved PubMedQA questions with $g\ge0.9$, trusting context beats keeping
the parametric answer by $+0.565$ ($0.772$ vs.\ $0.207$, McNemar $b{=}63,c{=}11$,
$p{\approx}5\times10^{-10}$). In the context-adverse regime it remains
uninformative: over $68$ moved MedQA questions $r(g,\text{benefit}){=}{-}0.05$, and
the high-$g$ bin is not significant ($-0.286$, $b{=}4,c{=}10$, $p{=}0.18$,
$n{=}21$). Thus exact-probe and separate-call audits agree without the
nondeterminism confound.

\paragraph{A second, independent reliability estimator: leave-one-out stability.}
Self-entailment comes from the attacked model, perhaps explaining its
adverse-regime null. We therefore test leave-one-out (LOO) stability, a
model-internal but \emph{not} self-judgment signal. For each moved question, ablate
each passage and re-answer. A flip is \textbf{robust} if it survives removing
\emph{every} single passage, and \textbf{fragile} if one passage is decisive, a
lone-distractor signature (\fmini, seeds 1--3, MedQA $44$ moved,
PubMedQA $96$ moved). Robust flips are less harmful / more beneficial than fragile
ones (MedQA mean benefit $-0.16$ robust vs.\ $-0.32$ fragile, PubMedQA $+0.73$ vs.\
$+0.59$). Continuously, LOO stability correlates with benefit better than
self-entailment in the evidence-hungry regime ($r{=}{+}0.356$ vs.\ $g$'s $+0.059$)
and \emph{modestly} better in the adverse regime ($r{=}{+}0.097$ vs.\ $+0.055$).
Yet it does not solve MedQA: keeping the parametric answer on every flip still
beats trusting robust ones ($0.500$ vs.\ $0.432$ accuracy on the moved set), and
LOO-gate vs.\ grounded-gate is indistinguishable ($b{=}9,c{=}8$, $p{=}1.0$).
Binary LOO is \emph{regime-confounded}: on PubMedQA, ``fragile'' usually means the
single \emph{gold} abstract is decisive ($52/70$ fragile flips still help), so LOO
measures the \emph{degree of support} and misses the \emph{sign}, and robust-only gating is
over-conservative. Thus (i) both self-entailment and LOO leave large residual
adverse-regime signal, leaving adversarial reliability estimation open, and (ii)
distinguishing harmful single-distractor from helpful single-gold dependence needs
\emph{provenance}, motivating provenance-aware LOO.

\paragraph{Summary.} Practically, the strongest and cheapest gate across our main
experiments (\fmini{} and Claude-family) is counterfactual answer-flip: it
\emph{filters} the pool with a marginal-utility evaluator instead of
\emph{judging} entailment, and retains the least context (Table~\ref{tab:c2},
$49$/$117$ tokens). Because the flip evaluator also compresses passages, mechanisms
could be conflated, and the isolation ablation (\S\ref{sec:isolation}) separates
them. The grounded gate isolates a reliability signal that works where context
helps (PubMedQA) but not where context is adversarial (MedQA). Thus
\emph{reliability estimation} is what limits marginal-utility
gating, and self-entailment alone is insufficient in the adverse regime.

\section{Learned signed-utility gate (full detail)}
\label{app:learned}
From per-question logs, we train a single-pass predictor of the \emph{signed}
outcome $\Delta\text{correct}\in\{-1,0,+1\}$ and admit context iff predicted
utility is positive. One gate trains on \emph{both} pooled regimes and is scored
per regime under GroupKFold(5) grouped by qid (no question leaks across folds),
using the shared \fmini{} answerer/pools ($n{=}600$). The \emph{two-regime
min-$\Delta$} is the smaller per-regime gain over best-fixed. It is $\ge 0$ only if
the gate matches or beats best-fixed on \emph{both} regimes
(Table~\ref{tab:learned}).

Two findings follow. First, \emph{reliability carries the signal}: features improve
two-regime min-$\Delta$ from $-0.057$ (influence only) to $-0.023$ after adding
groundedness and LOO stability, with gains concentrated in the evidence-hungry
regime ($0.717\!\to\!0.750$), matching the audit's asymmetry (\S\ref{sec:c2}). The
\emph{parameter-free} factored form $\hat u = m\,(2r-1)$ is also competitive: with
$r$ the LOO stability, it ties best-fixed on PubMedQA ($0.773$) and matches the
learned model on MedQA ($0.693$), so influence $\times$ reliability is adequate
functionally as well as descriptively. Second, \emph{no} learned gate reaches
min-$\Delta\ge0$: every variant is about two points below best-fixed on the
context-adverse regime ($0.703$ vs.\ $0.723$), the five-fold min-$\Delta$ spread is
entirely negative (best case $-0.049\pm0.046$), and the filtered flip gate
($0.730/0.793$, Table~\ref{tab:c2}) still beats the single-pass learned gates. At
this scale ($n{=}600$), self-entailment and LOO reliability features help but do not
solve adversarial-evidence reliability estimation. This negative result sharpens the open problem without closing it.

\begin{table}[h]
\centering
\small
\setlength{\tabcolsep}{2.5pt}
\resizebox{\linewidth}{!}{%
\begin{tabular}{@{}lcccc@{}}
\toprule
Gate (features) & MedQA & PubMedQA & min-$\Delta$ & fold min-$\Delta$ \\
\midrule
learned: influence          & 0.693 & 0.717 & $-0.057$ & $-0.075\pm0.052$ \\
learned: $+$confidence       & 0.703 & 0.733 & $-0.040$ & $-0.065\pm0.064$ \\
learned: $+$relevance        & 0.703 & 0.733 & $-0.040$ & $-0.065\pm0.056$ \\
learned: $+$reliability ($g$) & 0.703 & 0.750 & $-0.023$ & $-0.049\pm0.046$ \\
learned: full ($+$LOO)       & 0.703 & 0.750 & $-0.023$ & $-0.049\pm0.048$ \\
\addlinespace
factored $m(2r{-}1)$, $r{=}g$   & 0.693 & 0.757 & $-0.030$ & --- \\
factored $m(2r{-}1)$, $r{=}$LOO & 0.693 & 0.773 & $-0.030$ & --- \\
\bottomrule
\end{tabular}}
\caption{Learned signed-utility gate (GroupKFold$=5$ by qid, \fmini, $n{=}600$).
\emph{min-$\Delta$} is the smaller per-regime gain over best-fixed (MedQA $0.723$,
PubMedQA $0.773$). The final column gives mean$\pm$sd of min-$\Delta$ across the
five held-out folds. Model: gradient-boosted regressor ($200$ trees, depth $2$,
learning rate $0.05$, \emph{fixed and not tuned on eval folds}) predicting signed
$\Delta$correct. Reliability features improve the gate and the factored
$\hat u{=}m(2r{-}1)$ matches the unrestricted model, but none clears the adverse
regime, and every variant is consistent with min-$\Delta<0$. Oracle
admit/withhold is $0.757/0.813$; the filtered flip gate is $0.730/0.793$.}
\label{tab:learned}
\end{table}

\paragraph{Form-adequacy of the factorization.} Because movement is non-negative,
the gate admits iff $\hat u>0$, i.e.\ iff $r>\tfrac12$. Setting $r^\star{=}1$
exactly when admitting context does not hurt ($\Delta\text{correct}\ge0$) makes the
rule \emph{identical by construction} to the admit/withhold oracle. It recovers
$100\%$ of oracle headroom on \emph{both} regimes (Table~\ref{tab:oracle}), but as a
\emph{definitional upper bound}. It is not an empirical discovery and \emph{cannot fail},
since $m$ only selects $m>0$ questions and any monotone gate with free binary
reliability would pass. The narrow valid conclusion is that, over admit/withhold
actions, the factored \emph{form} $m(2r-1)$ does \emph{not itself preclude} the
routing ceiling with a perfect reliability label. It does \emph{not} show unique
correctness, nor that ``estimation'' is the only obstacle for richer actions
(partial filtering, abstention, down-weighting). The non-tautological evidence is
Table~\ref{tab:learned}: parameter-free $m(2r-1)$ ties the unrestricted GBM under
matched estimator capacity, suggesting no obvious disadvantage \emph{at our current
sample scale} ($n{=}600$). It does not show adequacy in general. Against this bound, internal
\emph{self-dual} estimators recover little: groundedness and LOO stability recover
$0\%$ or \emph{negative} fractions in the adverse regime, mis-ranking adversarial
evidence, and LOO recovers $0\%$ in the evidence-hungry regime. A test-optimally
thresholded magnitude-only gate recovers at most $\approx\!19\%$ of sweep headroom
and turns negative at $\rho{=}1$. This is ``same gate, different reliability
\emph{signals},'' not an equal-footing benchmark: oracle $r^\star$ reads the outcome
post hoc, unavailable at decision time. The sign is \emph{recoverable in principle}
from per-question reliability, but no model-internal, self-dual signal we tried
estimates it on the adversarial side of $\rho^\star$. A magnitude-only gate, tuned
test-optimally, cannot recover the sweep headroom because $m$ has the same
magnitude on both sides of $\rho^\star$.

\section{Noise-tolerance of the reliability estimator}
\label{app:noise}
\begin{figure}[h]
\centering
\includegraphics[width=\linewidth]{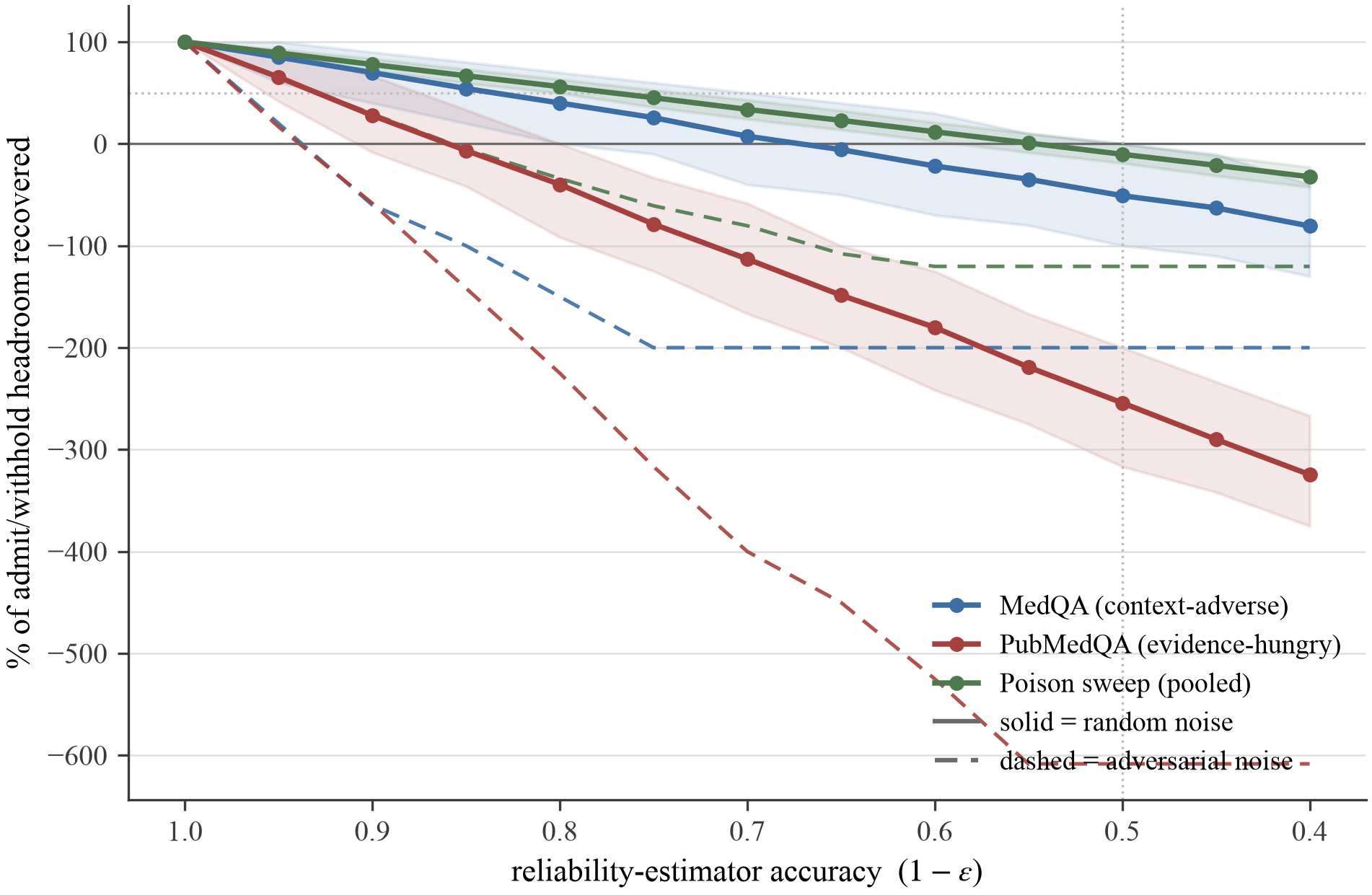}
\caption{Reliability noise-tolerance (\fmini, existing logs, no new LLM calls). A
reliability estimator with sign-accuracy $1{-}\epsilon$ against the oracle is
plugged into the factored gate $\hat u{=}m(2r{-}1)$, and curves show the \% of
admit/withhold headroom recovered. \emph{Solid} = random (i.i.d.) label noise (mean
over $400$ draws, shaded $95\%$ band); \emph{dashed} = adversarial noise that
mis-ranks the hardest context-hurts questions first. At accuracy $1$ both meet the
(definitional) oracle bound, and below $0.5$ the random arm goes negative.
Random-noise break-even: $\approx\!0.67$ (MedQA), $\approx\!0.86$ (PubMedQA),
$\approx\!0.55$ (poison mixture, a \emph{pooled} figure, per-rate $0.51$--$0.85$ in
Table~\ref{tab:noiserho}). Adversarial-noise break-even rises to
$\approx\!0.94$/$0.94$/$0.86$, so a real estimator's requirement lies between the
arms.}
\label{fig:noise}
\end{figure}

Because the oracle row cannot fail, it does not measure difficulty. We degrade it:
a simulated estimator agrees with $r^\star$ on a fraction $1{-}\epsilon$ of moved
questions and is flipped on the rest. This noisy $\hat r$ enters the \emph{same}
factored gate, and we plot recovered headroom against accuracy $1{-}\epsilon$
(Monte Carlo over $400$ noise draws per point; Fig.~\ref{fig:noise}). This
\emph{can} fail (recovery falls smoothly and turns negative below $0.5$), so it
measures deployable accuracy. Required accuracy depends on headroom. In the
\emph{natural} regimes, best-fixed is already within $3$--$4$ points of oracle, so
the bar is high: half the tiny headroom needs $\approx\!84\%$ accuracy on MedQA and
$\approx\!93\%$ on PubMedQA, and \emph{breaking even} needs
$\approx\!67\%$/$\approx\!86\%$. A few mis-gated pivotal questions erase the gain.
In the \emph{poison-mixture} regime (all $\rho$ pooled), intermediate poison rates
create $10.2$-point headroom, so the \emph{optimistic} i.i.d.\ noise bar is lower:
$\approx\!55\%$ accuracy beats best-fixed, and $\approx\!77\%$ recovers half the
headroom (tight $95\%$ bands, $n{=}1500$). Because real errors are \emph{not}
i.i.d., an adversarial-noise arm flips hard context-hurts questions first,
raising mixture break-even to $\approx\!86\%$, so the true requirement lies in
$[0.55,0.86]$. Reliability need not be \emph{perfect}, but near-oracle benchmarks
make the prize small, and higher-headroom adversarial mixtures like the poison sweep
are the tractable target.

Three caveats. First, random flips are \emph{optimistic}: errors are i.i.d.\ and
difficulty-independent, unlike real learned errors, which are structured,
distractor-plausibility-correlated, and concentrated on hard adversarial questions
(our $g$/LOO rows recover $-90\%$, i.e.\ \emph{worse} than random, on the adverse
side). A worst-case \emph{adversarial-noise} arm flips oracle labels first on
context-hurts pivotal questions and then by descending $|m|$ (Fig.~\ref{fig:noise},
dashed), pushing break-even to $\approx\!0.94$ on both natural regimes and
$\approx\!0.86$ on the mixture. Real estimators therefore likely face a higher bar,
and the random curve is an upper envelope and should not be read as a forecast. Second, ``accuracy'' is over all
moved ($m{>}0$) questions, but only \emph{pivotal} ones (where admitting changes
correctness, $\text{na}\neq\text{cb}$) matter. They are $18.5\%$/$41.3\%$ of moved
questions on MedQA/PubMedQA and $31.2\%$ on the mixture. Non-pivotal sign errors
are ``free,'' so the consequential-question bar is steeper. Third, pooled
$\approx\!55\%$ break-even is for the \emph{heterogeneous mixture} and does not hold
for a single rate: by $\rho$ (Table~\ref{tab:noiserho}), within-rate break-even ranges from
$0.51$ (at $\rho{=}0.5$, largest headroom) to $0.85$ (at $\rho{=}0$, little to
win). The ``forgiving bar'' holds in intermediate/high-poison rates carrying the
headroom, while pooling also credits implicit $\rho$ detection.

\begin{table}[h]
\centering
\small
\setlength{\tabcolsep}{3pt}
\begin{tabular}{@{}lcccc@{}}
\toprule
$\rho$ & headroom & pivotal & break-even & $50\%$-rec. \\
\midrule
$0.00$ & $+0.043$ & $41.2\%$ & $0.85$ & $0.93$ \\
$0.25$ & $+0.070$ & $27.9\%$ & $0.63$ & $0.82$ \\
$0.50$ & $+0.087$ & $25.7\%$ & $0.51$ & $0.76$ \\
$0.75$ & $+0.063$ & $26.8\%$ & $0.66$ & $0.83$ \\
$1.00$ & $+0.090$ & $33.5\%$ & $0.67$ & $0.84$ \\
\midrule
pooled & $+0.102$ & $31.2\%$ & $0.55$ & $0.77$ \\
\bottomrule
\end{tabular}
\caption{Noise-tolerance stratified by poison rate $\rho$ (\fmini, existing logs,
$400$ MC draws/point). ``pivotal'' is the fraction of moved questions where
admitting changes correctness. ``Break-even'' and ``$50\%$-rec.''\ are the estimator
sign-accuracies at which the noisy-$\hat r$ gate matches best-fixed and recovers
half the headroom. The pooled break-even ($\approx\!0.55$) sits at the forgiving
end. Within a single rate the bar is $0.51$--$0.85$, lowest where headroom is
largest.}
\label{tab:noiserho}
\end{table}

\section{Supervised reliability estimators (full detail)}
\label{app:supervised}
Because Table~\ref{tab:oracle}'s estimator rows are \emph{unsupervised} and
\emph{self-dual} (groundedness $g$, LOO stability), perhaps supervision could
recover the sign. For each regime, we fit $L_2$ logistic regression (features
standardized within each training fold, class-balanced) and a gradient-boosted tree
(hyperparameters fixed a priori and not tuned on evaluation folds) to predict
$r^\star{=}1[\Delta\text{correct}\ge0]$ from all inference-time features: answer
movement, closed-book/context max-probability and entropy, answer agreement,
retrieval top-score, and self-dual $g$ and LOO signals. Training and evaluation use
only \emph{moved} ($m{>}0$) questions (the actionable set), with strictly
out-of-fold $5$-fold cross-validation \emph{grouped by question}, so no question
(across its $3$ seeds, and in poison logs its $5$ rates) crosses train/test. We
repeat random fold assignment $20$ times and report the mean with a
$2.5$--$97.5$ percentile band. These \emph{repeated-split intervals} measure
partition variability and do not give population confidence (Table~\ref{tab:supervised}).

On the two \emph{natural} regimes, supervision still fails: even the richest
features recover only $-16\%$ to $-20\%$ of headroom, no better than always
admitting. Their sign accuracies (up to $0.925$) exceed the $0.67$/$0.86$
random-noise break-even accuracies from Fig.~\ref{fig:noise}, yet their routing
utility is below break-even because their errors fall on the pivotal questions. (PubMedQA logistic is worse, $-247\%$: class-balancing a
near-degenerate minority under a linear model over-admits wrong pivotal questions
and erases tiny headroom. The nonlinear gradient-boost, at $-15.8\%$, is the more
reliable readout. Its $0.925$ raw sign-accuracy with negative recovery is the
noise-tolerance curve's pivotal-error sensitivity on a near-oracle task.) Thus
self-dual features carry no decision-time signal separating helpful from harmful
context on these benchmarks. The negative reflects the available signals and
cannot be blamed on two weak estimators.

On the \emph{poison mixture}, gradient boosting clears best-fixed, recovering
$+16.2\%$ of the larger headroom (repeated-split band $[+10.1,+21.9]$, gate
$0.607$ vs.\ best-fixed $0.591$). We test whether this is \emph{regime detection}
instead of per-question reliability, because the logs include
$\texttt{n\_distract}{=}4\rho$, a deterministic relabeling of poison rate. An
\texttt{n\_distract}-\emph{only} model (rate threshold or one-feature
gradient-boost) recovers $0\%$: rate alone buys nothing because $r^\star{=}1$ is
the majority label at \emph{every} rate, making ``admit'' regime-optimal. Within a
fixed $\rho$ (constant, uninformative \texttt{n\_distract}), a supervised movement
gate recovers \emph{negative} headroom at every rate ($-17\%$ to $-53\%$), no
better than always admitting. The pooled $+16\%$ therefore comes from their
\emph{interaction}: movement dominates (importances $0.81$ movement vs.\ $0.19$
\texttt{n\_distract}), and provenance lets the gate \emph{re-read the sign of
influence across the $\rho^\star$ boundary}, admitting movement on the clean side
and distrusting it on the poisoned side. The effect is real but narrow:
$\texttt{n\_distract}{=}4\rho$ is a ground-truth sweep artifact unavailable in real
pipelines, where identifying distractors is the problem, explaining non-transfer to
natural regimes. Because distractor length covaries with $\rho$, a length-matched
control sweep confirms the signal is not merely length and preserves the poison law
and geometric estimator (\S\ref{sec:poison}, App.~\ref{app:rhohat}).

\begin{table}[h]
\centering
\small
\setlength{\tabcolsep}{2.5pt}
\resizebox{\linewidth}{!}{%
\begin{tabular}{@{}lcccc@{}}
\toprule
Regime / estimator & acc & gate & \% rec. & util.\ vs.\ b.-e. \\
\midrule
\multicolumn{5}{@{}l}{\emph{MedQA (adverse)}: best-fixed $0.723\!\to\!$ oracle $0.757$, b.-e.\ $0.67$} \\
\;always-admit          & --    & 0.690 & $-100\%$  & --- \\
\;logistic (rich feats) & 0.871 & 0.717 & $-19.5\%$ & below \\
\;grad-boost            & 0.871 & 0.698 & $-77.0\%$ & below \\
\midrule
\multicolumn{5}{@{}l}{\emph{PubMedQA (hungry)}: best-fixed $0.773\!\to\!$ oracle $0.813$, b.-e.\ $0.86$} \\
\;always-admit          & --    & 0.773 & $0\%$     & --- \\
\;logistic (rich feats) & 0.768 & 0.674 & $-247\%$  & below \\
\;grad-boost            & 0.925 & 0.767 & $-15.8\%$ & below \\
\midrule
\multicolumn{5}{@{}l}{\emph{Poison mixture}: best-fixed $0.591\!\to\!$ oracle $0.693$, b.-e.\ $0.55$} \\
\;always-admit                      & --    & 0.591 & $0\%$     & --- \\
\;grad-boost, mvmt$+$\texttt{n\_distract} & 0.856 & 0.607 & $\mathbf{+16.2\%}$ & \textbf{clears} \\
\;\quad\emph{abl.:} movement only         & 0.820 & 0.581 & $-9.5\%$  & below \\
\;\quad\emph{abl.:} \texttt{n\_distract} only & -- & 0.591 & $0\%$     & --- \\
\;\quad\emph{abl.:} within-$\rho$ (mvmt) & -- & -- & $-17$ to $-53\%$ & below \\
\bottomrule
\end{tabular}}
\caption{Supervised reliability estimators (\fmini, existing logs, moved questions
only, $5$-fold CV grouped by question, out-of-fold, mean over $20$ random fold
assignments). ``acc'': sign-accuracy vs.\ $r^\star$. ``gate'': factored-gate
accuracy. ``\% rec.'': recovered admit/withhold headroom (positive $=$ beats
best-fixed). b.-e.: random-noise break-even accuracy. ``util.\ vs.\ b.-e.'': whether routing utility is below that of a
random-noise estimator at its break-even accuracy (Fig.~\ref{fig:noise}), which
recovers $0\%$. High sign accuracy can still give utility below break-even. Supervision
fails on the natural regimes. On the poison mixture it clears best-fixed, but the
lower block shows the gain is a movement$\times$regime interaction with the regime
label $\texttt{n\_distract}{=}4\rho$ and is not a deployable per-question signal.}
\label{tab:supervised}
\end{table}

\paragraph{Why supervision fails: the sign test lives on the context-hurts
questions.} Sign errors on the $60$--$80\%$ of moved questions that are
\emph{non}-pivotal are free (admitting context does not change outcome), so
headline accuracy such as MedQA's $0.871$ comes from irrelevant questions.
Restricting to pivotal questions and splitting them into \emph{help}
($r^\star{=}1$, admitting flips wrong to right) and \emph{hurt} ($r^\star{=}0$,
admitting flips right to wrong) exposes the mechanism (Table~\ref{tab:pivotal}).
Every self-dual estimator, and always-admit, scores $0.00$ on hurt in all three
regimes, so no context-hurts question is caught. They default to admit, free on help
but useless when withholding is required. Supervision does not fix natural
benchmarks: balanced logistic trades failures (on MedQA it withholds almost
everything, reaching hurt-accuracy $0.90$ but collapsing help-accuracy to $0.00$),
and no estimator beats the pivotal majority-class rate ($0.667$ MedQA, $0.859$
PubMedQA). Only poison-mixture gradient-boost lifts hurt-accuracy off zero
($0.37$), and only with regime label \texttt{n\_distract}${=}4\rho$ in hand. The
available signals cannot identify context-hurts questions, and noise does not
explain this.

\begin{table}[h]
\centering
\small
\setlength{\tabcolsep}{2.5pt}
\resizebox{\linewidth}{!}{%
\begin{tabular}{@{}lccc@{}}
\toprule
Regime / estimator & piv-acc & help & hurt \\
\midrule
\multicolumn{4}{@{}l}{\emph{MedQA}: piv.\ $18.5\%$, maj.\ $0.667$ (help$=$10, hurt$=$20)} \\
\;always-admit / self-dual $g$ & 0.333 & 1.00 & 0.00 \\
\;SUP logistic                 & 0.600 & 0.00 & 0.90 \\
\;SUP grad-boost               & 0.367 & 0.40 & 0.35 \\
\midrule
\multicolumn{4}{@{}l}{\emph{PubMedQA}: piv.\ $41.3\%$, maj.\ $0.859$ (help$=$73, hurt$=$12)} \\
\;always-admit / self-dual     & 0.859 & 1.00 & 0.00 \\
\;SUP grad-boost               & 0.835 & 0.97 & 0.00 \\
\midrule
\multicolumn{4}{@{}l}{\emph{Poison mixture}: piv.\ $31.2\%$, maj.\ $0.546$ (help$=$184, hurt$=$153)} \\
\;always-admit                 & 0.546 & 1.00 & 0.00 \\
\;SUP grad-boost \texttt{+n\_distract} & 0.626 & 0.84 & \textbf{0.37} \\
\bottomrule
\end{tabular}}
\caption{Pivotal-question re-analysis (\fmini, existing logs, grouped out-of-fold).
``piv.'': pivotal fraction of moved questions. ``maj.'': pivotal majority-class
rate. ``help''/``hurt'': accuracies on the $r^\star{=}1$/$r^\star{=}0$ pivotal
halves; \textbf{hurt is the sign test}. Every self-dual estimator scores
hurt${=}0.00$. Only the poison gradient-boost, given the regime label, exceeds it.}
\label{tab:pivotal}
\end{table}

\section{Geometry-based $\hat\rho$ (full detail)}
\label{app:rhohat}
The supervised win above uses an oracle feature: $\texttt{n\_distract}{=}4\rho$ is
the poison rate itself, unavailable in deployed systems. Our non-oracle $\hat\rho$
uses candidate-pool \emph{retrieval geometry}: mean/min/std/max pairwise cosine,
Gram-matrix spectral concentration and normalized eigengap, and query--passage
cosine profile (max, mean, spread, peak-to-mean gap). Gold support chunks come from
one coherent document, whereas retrieved distractors are topically adjacent but
mutually incoherent. As $\rho$ rises, pool coherence should fall and the
query-alignment peak flatten. Geometry comes from cached sentence embeddings, with
no new model calls and no answer or outcome labels. Pools are reconstructed from
logged-run seeds. Grouped-by-question out-of-fold splits keep \emph{all} $5$
poison-rate variants of a question (and all $3$ seeds) together, preventing
near-duplicate test-pool leakage.

Geometry tracks poison rate. A gradient-boosted regressor from geometry to
\texttt{n\_distract} correlates with true rate at Spearman $+0.73$ (Pearson
$+0.75$), with mean prediction monotone in true rate ($1.15, 1.34, 1.69, 2.38,
3.49$ for \texttt{n\_distract} $0$--$4$). Fed through the factored gate,
\emph{geometry$+$movement} recovers $+14.2\%$ $[+7.8,+19.3]$ of admit/withhold
headroom on the poison mixture, above movement-only ($-10.7\%$) and always-admit
($0\%$) (Table~\ref{tab:rhohat}). A \emph{paired} identical-split comparison with
the oracle provenance ceiling gives mean difference $-3.2\%$ and $95\%$ interval
$[-9.8,+3.6]$, including zero on the original sweep. The length-matched control
below lowers this, so we do not claim parity. The poison-law rule (admit iff
$\hat\rho<\rho^\star$, i.e.\ predicted $\texttt{n\_distract}<2$) recovers $+22.5\%$
and is not knife-edge ($+17.2\%/+22.5\%/+24.7\%$ at
$\texttt{n\_distract}<1.5/2.0/2.5$). It is an interpretation \emph{induced by the
sweep it is measured on} and was not tested in held-out deployment.

\begin{table}[h]
\centering
\small
\setlength{\tabcolsep}{2.5pt}
\resizebox{\linewidth}{!}{%
\begin{tabular}{@{}lcc@{}}
\toprule
Poison mixture: best-fixed $0.591\!\to\!$ oracle $0.693$ & gate & \% recovered \\
\midrule
\;always-admit (moved)                        & 0.591 & $0\%$ \\
\;movement only [GBM]                          & 0.580 & $-10.7\%$ \\
\;\emph{oracle} mvmt$+$\texttt{n\_distract} [GBM] (ceiling) & 0.609 & $+18.4\%$ $[+11.7,+23.9]$ \\
\;geometry only [GBM]                          & 0.590 & $-0.7\%$ \\
\;geometry only [logistic]                     & 0.600 & $+8.8\%$ $[+0.8,+14.7]$ \\
\;\textbf{geometry$+$movement} [GBM]           & 0.605 & $\mathbf{+14.2\%}$ $[+7.8,+19.3]$ \\
\;$\hat\rho$-rule: admit iff $\hat\rho<\rho^\star$ & 0.614 & $+22.5\%$ $[+20.6,+24.9]$ \\
\bottomrule
\end{tabular}}
\caption{Non-oracle geometry estimator $\hat\rho$ on the poison mixture (\fmini{}
logs $+$ cached-embedding geometry; grouped-by-qid out-of-fold with all rates/seeds
held jointly, 20 repeated splits, where $95\%$ intervals reflect split-to-split variation).
``ceiling'' uses the oracle feature \texttt{n\_distract}, while every geometry arm uses
only inference-time pool geometry. A paired test on the original sweep does not
separate geometry$+$movement from the ceiling (diff $-3.2\%$, $[-9.8,+3.6]$), but a
length-matched control sweep tightens this to strictly below the ceiling (diff
$-12.9\%$, $[-22.6,-5.1]$).}
\label{tab:rhohat}
\end{table}

\paragraph{What is $\hat\rho$ really measuring? A length control.}
Geometry is a \emph{provenance-free proxy for the pool's support/distractor mixture
ratio in this specific construction} and is not a general reliability signal. Increasing
$\rho$ swaps coherent same-document chunks for incoherent retrieved ones. Part is a
\emph{length} artifact: retrieved distractors are longer than gold sentence-chunks
(median $128$ vs.\ $45$ words), so passage length co-varies with $\rho$. Two
controls bound this. \emph{Statistically}, on the original sweep a length-only
regressor predicts rate slightly \emph{better} than geometry (Spearman $+0.82$ vs.\
$+0.73$), and residualizing geometry on pool length statistics halves correlation
($+0.73\!\to\!+0.45$): length dominates, though coherence survives. \emph{By
construction}, we re-estimate $\hat\rho$ on the length-matched sweep. Ordering
\emph{reverses}: geometry tracks rate \emph{better} than length ($+0.51$ vs.\
$+0.41$), and residualized coherence persists ($+0.39$). Because truncation
\emph{compresses} distractor length range (App.~\ref{app:lendiag}), helping the
length-only score fall, we read $+0.51$/residual $+0.39$ only as evidence that pool
\emph{coherence} supplies a length-\emph{orthogonal} signal under equalization. On
the length-matched mixture, geometry$+$movement still recovers significant
$+13.0\%$ $[+5.1,+20.8]$ of the ceiling. But the paired identical-split comparison
is unambiguous: geometry$+$movement recovers $+10.3\%$ against the oracle ceiling's
$+23.1\%$, a gap of $-12.9\%$ $[-22.6,-5.1]$ that \emph{excludes} zero. Under length
control we drop parity: coherence geometry is real, non-oracle,
length-independent, and partial, and explicit provenance carries strictly more.
Because length matching compresses the length predictor's range, geometry's
post-matching edge could be partly \emph{manufactured}, so we rely only on survival of
a length-\emph{independent} coherence signal.

\paragraph{Transfer.} Because geometry, unlike \texttt{n\_distract}, is
computable on natural pools, we train on the poison mixture and \emph{run} on MedQA
and PubMedQA. It does not route them: the gradient-boosted gate admits nearly
everything (admit-rate $0.99$ on context-adverse MedQA, $1.00$ on evidence-hungry
PubMedQA), while the logistic gate admits almost nothing ($0.01$, $0.05$). Neither
reproduces withhold-MedQA/admit-PubMedQA, and both underperform best-fixed. Geometry
that separates gold-abstract chunks from textbook distractors within the poison
construction does not off the shelf separate natural regimes. Reliability is thus
\emph{estimable without oracle provenance in-distribution on the poison-mixture
construction}, but transferable estimation across pool constructions remains open.

\section{Per-rate values for the poison sweep}
\label{app:poison}
Table~\ref{tab:poison} gives the per-$\rho$ correlation $r(m,\Delta\text{correct})$
with a $2000$-resample bootstrap $95\%$ CI, and the net pool benefit
(naive $-$ closed-book), pooled over three subsamples ($n{=}300$ per rate). The
correlation decreases monotonically across the five tested rates. The $\rho{=}0$ and
$\rho{=}1$ CIs exclude zero (with opposite signs) while the mid-rates straddle it,
so the sign change is supported at the endpoints and the crossing at
$\rho^\star\!\approx\!0.49$ is an interpolation between the two rates that bracket
it. Pool mean length correlates with $\rho$ at Pearson $+0.83$ in this sweep.

\begin{table}[h]
\centering
\small
\begin{tabular}{@{}cccc@{}}
\toprule
$\rho$ & $r(m,\Delta\text{correct})$ & bootstrap $95\%$ CI & net benefit \\
\midrule
0.00 & $+0.577$ & $[+0.420,+0.721]$ & $+0.210$ \\
0.25 & $+0.201$ & $[-0.005,+0.394]$ & $+0.050$ \\
0.50 & $-0.008$ & $[-0.219,+0.194]$ & $-0.003$ \\
0.75 & $-0.223$ & $[-0.420,-0.029]$ & $-0.060$ \\
1.00 & $-0.294$ & $[-0.457,-0.126]$ & $-0.093$ \\
\bottomrule
\end{tabular}
\caption{Poison-rate sweep, per-rate values (PubMedQA, \fmini, $K{=}4$,
$n{=}300$/rate). Bootstrap $95\%$ CIs on $r$ from $2000$ resamples.}
\label{tab:poison}
\end{table}

\section{Length diagnostics and the length-matched poison sweep}
\label{app:lendiag}
Table~\ref{tab:lendiag} reports the passage word-count distributions that motivate the
length-matched sweep (\S\ref{sec:poison}) and the per-rate sign-crossing correlations under
matching. In the original sweep the retrieved distractors are far longer than the gold
sentence-chunks (median $129$ vs.\ $44$ words), and because higher $\rho$ swaps short gold slots
for long distractor slots, the pool's mean length rises steeply with the poison rate
(Pearson $+0.83$). Truncating each distractor to the median gold-chunk length in its pool removes
the disparity (matched distractor median $38$ words) and \emph{reverses} the
length--$\rho$ covariance to $-0.23$: length no longer increases with the poison rate, so a pure
length/attention-dilution account would predict the \emph{opposite} of the observed sign reversal.
Two residual imperfections keep the control honest: (i) the matched distractors are marginally
\emph{shorter} than gold ($38$ vs.\ $44$ words), a small mismatch in the opposite direction, and
(ii) truncation compresses the distractor length \emph{range} (std $37\!\to\!17$, IQR
$50\!\to\!22$), which is part of why a length-only predictor of $\hat\rho$ loses ground to
geometry under matching (App.~\ref{app:rhohat}). We therefore treat the surviving geometric signal
as orthogonal to length and do not count it as a clean head-to-head win. Truncation may also reduce distractor
\emph{potency} by cutting semantic setup or narrative coherence, ruling out a simple length-count
explanation but not full length-\emph{distribution} matching. The length-matched per-rate
correlations (bottom block) fall monotonically with CIs that separate the $\rho{=}0$ and
$\rho{=}1$ endpoints from zero, mirroring the original sweep.

\begin{table}[h]
\centering
\small
\setlength{\tabcolsep}{3pt}
\begin{tabular}{@{}lcccccc@{}}
\toprule
Passages & mean & med. & std & IQR & min & max \\
\midrule
gold chunks              & $49.3$ & $44$ & $26.0$ & $32$ & $6$ & $173$ \\
distr.\ (original)       & $115.0$ & $129$ & $37.0$ & $50$ & $3$ & $172$ \\
distr.\ (len.-matched)   & $38.5$ & $38$ & $17.4$ & $22$ & $1$ & $114$ \\
\bottomrule
\end{tabular}

\vspace{0.5em}
\begin{tabular}{@{}lc@{}}
\toprule
Pool mean length vs.\ $\rho$ & Pearson \\
\midrule
original sweep                   & $+0.83$ \\
length-matched sweep             & $-0.23$ \\
\bottomrule
\end{tabular}

\vspace{0.5em}
\begin{tabular}{@{}ccc@{}}
\toprule
$\rho$ (len.-matched) & $r(m,\Delta\text{correct})$ & bootstrap $95\%$ CI \\
\midrule
0.00 & $+0.577$ & $[+0.425,+0.733]$ \\
0.25 & $+0.190$ & $[-0.012,+0.384]$ \\
0.50 & $+0.006$ & $[-0.222,+0.233]$ \\
0.75 & $-0.157$ & $[-0.371,+0.052]$ \\
1.00 & $-0.424$ & $[-0.591,-0.250]$ \\
\bottomrule
\end{tabular}
\caption{Length diagnostics (PubMedQA, $K{=}4$, seeds $1$--$3$, word counts). Top:
passage-length statistics before/after truncation. Middle: correlation of pool mean
length with $\rho$. Bottom: length-matched per-rate $r(m,\Delta)$ with
$2000$-resample bootstrap $95\%$ CIs.}
\label{tab:lendiag}
\end{table}

\section{Cost accounting details}
\label{app:cost}
Every gate runs a closed-book probe and a full-pool probe on every question, so the
flip and grounded gates use $2$--$2.6$ LLM calls/question versus naive retrieval's
single call. They process the pool at least once and add probes. Our token counts
use a \texttt{len}/4 proxy. We validated it against the real \texttt{cl100k\_base}
BPE tokenizer on the actual passage corpus ($125{,}847$ MedQA snippets, $300$
PubMedQA abstracts) and find it \emph{overcounts} real tokens by only $\sim\!10\%$
(aggregate factor $0.908$ for MedQA snippets, $0.895$ for PubMedQA abstracts).
Applying the correction, the retained final-answer context is $\approx15$/$83$ real
tokens (Claude) and $45$/$105$ (\fmini) for MedQA/PubMedQA. The reported
retained-context \emph{percentages} ($1.5\%$, $8.4\%$) are invariant, because
numerator and denominator are the same text type and share the correction factor.
A full end-to-end dollar/latency accounting would therefore \emph{erase} the raw
``cheaper'' framing for a single-model deployment (as Table~\ref{tab:cost} makes
explicit) while preserving it for a cheap-gate/expensive-final-model cascade.

\end{document}